\pdfoutput=1
\documentclass{article}

\usepackage[T1]{fontenc}
\usepackage[protrusion=true,expansion=false]{microtype}
\usepackage{graphicx}
\usepackage{subcaption}
\usepackage{booktabs}
\usepackage{hyperref}
\hypersetup{
  colorlinks=true,
  citecolor=blue!50!black,
  linkcolor=blue!50!black,
  urlcolor=blue!50!black
}

\newif\ifanonymous
\anonymousfalse

\ifanonymous
  \usepackage{icml2027}
  \newcommand{\codeurl}{\url{https://anonymous.4open.science/r/SCADA-DCC8}}
\else
  \usepackage[preprint]{icml2027}
  \newcommand{\codeurl}{\url{https://github.com/Lee612-1/SCADA}}
\fi

\usepackage{amsmath}
\usepackage{amssymb}
\usepackage{mathtools}
\usepackage{amsthm}
\usepackage{xcolor}
\usepackage{multirow}
\usepackage{placeins}

\theoremstyle{plain}
\newtheorem{theorem}{Theorem}[section]
\newtheorem{proposition}[theorem]{Proposition}

\theoremstyle{remark}
\newtheorem{remark}[theorem]{Remark}

\newcommand{\method}{\textsc{SCADA}}

\icmltitlerunning{Double Blindness and Parsimony in Heterogeneous Molecular Ensembles}

\begin{document}

\twocolumn[
\icmltitle{Double Blindness and Parsimony in Heterogeneous Molecular Ensembles under Scaffold Shift}

\icmlsetsymbol{equal}{*}

\ifanonymous
\begin{icmlauthorlist}
\icmlauthor{Anonymous Authors}{anon}
\end{icmlauthorlist}
\icmlaffiliation{anon}{Anonymous Institution, Anonymous City, Anonymous Region, Anonymous Country}
\icmlcorrespondingauthor{Anonymous Author}{anon.email@domain.com}
\else
\begin{icmlauthorlist}
\icmlauthor{Yanting Li}{hkustgz}
\icmlauthor{Lei Wang}{jnu}
\icmlauthor{Wen-Cai Ye}{jnu}
\icmlauthor{Enyan Dai}{hkustgz}
\icmlauthor{Li Liu}{hkustgz}
\end{icmlauthorlist}
\icmlaffiliation{hkustgz}{Hong Kong University of Science and Technology (Guangzhou)}
\icmlaffiliation{jnu}{Jinan University, Guangzhou}
\icmlcorrespondingauthor{Li Liu}{avrillliu@hkust-gz.edu.cn}
\fi

\icmlkeywords{Molecular Property Prediction, ADMET, Ensemble Arbitration, Law of Total Variance, Uncertainty Quantification, Conformal Prediction, ICML}

\vskip 0.25in
]

\printAffiliationsAndNotice{}

\begin{abstract}
Scientific machine learning routinely combines foundation models, neural networks, and tabular learners, yet ensembling heterogeneous predictors under structured shift remains poorly understood.
Drug-discovery ADMET assays exemplify this regime, with discrete Bemis--Murcko scaffold shifts, incompatible scales, and shifting paradigm dominance.
We diagnose why standard heuristics fail here and establish two structural principles governing reliability and complexity.
First, we uncover \emph{double blindness} in ensemble uncertainty: disagreement misses errors when diverse models trained on the same library share a bias (\emph{agreement blindness}), while post-stacking fold variance loses opposing shifts cancelled in the average (\emph{fold-cancellation blindness}).
Applying the Law of Total Variance to existing $K$-fold models yields an exact, parameter-free, single-query three-way ANOVA identity separating both effects, plus a Delta-Method \emph{aleatoric--epistemic boundary} predicting when calibrated entropy governs binary risk versus when fold sensitivity dominates regression.
Second, we establish \emph{dual parsimony}: a provably dimension-free single-parameter local probe shows that dynamic routers fail not merely from high-dimensional overfitting but from scarce local signal, and linear residual fusion with fold sensitivity beats nonlinear learners.
Across 22 TDC-ADMET and 45 external MoleculeNet assays, aligned convex stacking plus fold sensitivity (\method{}) ranks first among 13 ensembles, lifts blind-spot AUROC up to $0.799$ externally, and cuts conformal Interval Scores by up to $19.5\%$.
Code: \codeurl.
\end{abstract}

\section{Introduction}
\label{sec:intro}

Across scientific machine learning, practitioners rarely deploy a single monolithic model; real pipelines combine frozen pretrained foundation models, domain-specific neural networks, and classical tabular learners.
In drug-discovery ADMET prediction, however, three realities break standard i.i.d.\ ensembling~\citep{ferreira2019admet,stokes2020deep,huang2021therapeutics}.
First, medicinal chemistry advances across discrete \emph{Bemis--Murcko scaffold shifts}~\citep{bemis1996properties}, as well as harder structural frontiers~\citep{zheng2026beyond}, on modest wet-lab datasets, violating smooth covariate-shift assumptions.
Second, no single representation dominates across endpoints~\citep{deng2023systematic,tdc2026critical}: fingerprint boosted trees~\citep{notwell2023admet} capture local structural alerts, graph foundation models~\citep{klaser2024minimol,hu2020strategies} capture global physicochemical trends, and message-passing networks~\citep{yang2019analyzing} or SMILES transformers~\citep{chithrananda2020chemberta} offer complementary inductive biases, yet emit outputs on incompatible scales spanning skewed probabilities, heavy-tailed pharmacokinetic rankings, and physical units.
Third, decision stakes are sharply asymmetric: false reassurance on an unfamiliar toxic or insoluble scaffold wastes costly synthesis cycles, whereas unnecessary abstention discards viable chemical matter.

\begin{figure*}[t]
  \centering
  \includegraphics[width=0.84\textwidth]{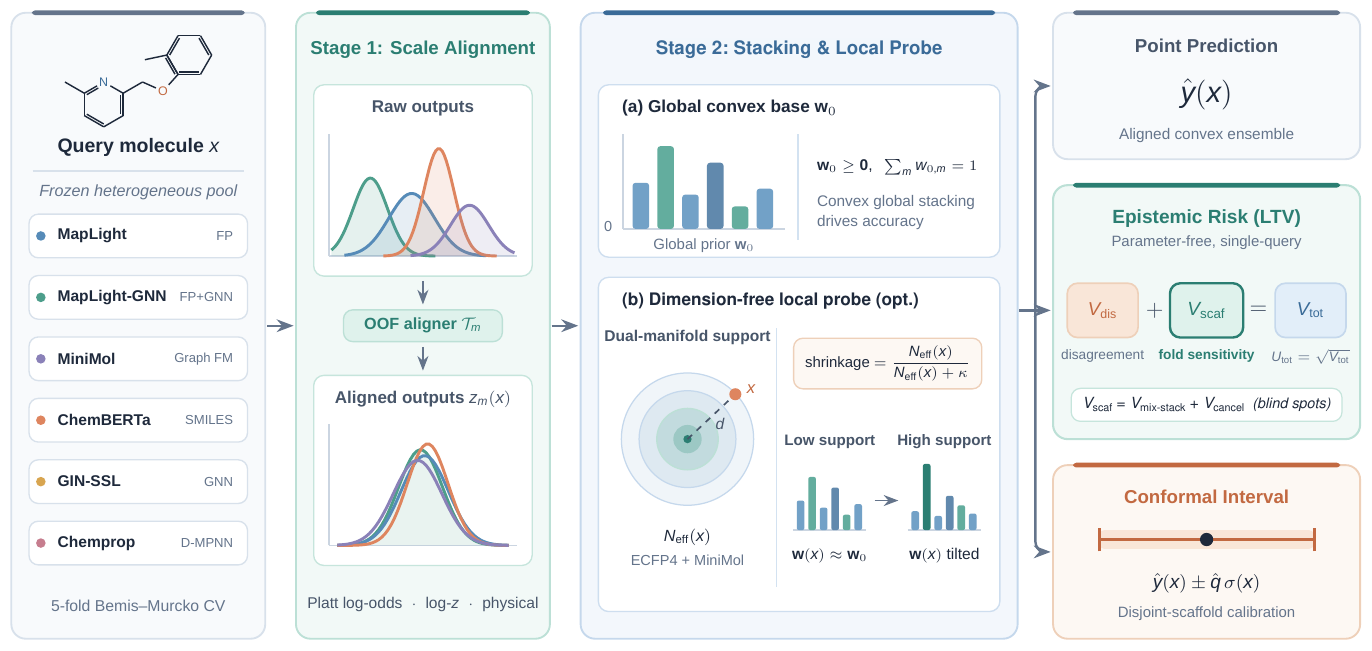}
  \caption{Operational view of \method{} implementing our two structural principles. Frozen heterogeneous paradigms trained under shared Bemis--Murcko $K$-fold CV emit OOF and fold-level test predictions. Stage~1 aligns outputs into task-appropriate spaces; Stage~2 fits a convex global base $\boldsymbol{w}_0$ alongside an optional dimension-free single-parameter local probe; Stage~3 computes parameter-free, single-query three-way ANOVA uncertainty ($U_{\mathrm{tot}}{=}\sqrt{V_{\mathrm{dis}}{+}V_{\mathrm{scaf}}}$) and cross-scaffold conformal intervals.}
  \label{fig:hero}
\end{figure*}

Deploying frozen heterogeneous ensembles in this regime exposes two open mechanistic questions for machine learning under structured shift~\citep{wolpert1992stacked,caruana2004ensemble,ovadia2019trust,yao2023gnnmoce}.
First, \textbf{double blindness in ensemble uncertainty:} \emph{why do both cross-architecture consensus and naive ensemble fold variance miss severe errors on novel scaffolds, and when does fold sensitivity actually dominate risk?}
Conventional heuristics equate cross-paradigm disagreement ($U_{\mathrm{dis}}$) with epistemic risk~\citep{hirschfeld2020uncertainty,scalia2020evaluating}.
Under scaffold shift, however, diverse models trained on the \emph{same} historical chemical library inherit the \emph{same} training-manifold gaps, producing \emph{agreement blindness}: paradigms agree closely while sharing a large bias.
Even when $K$-fold CV models are retained, measuring the fold variance of the \emph{final stacked ensemble} ($U_{\mathrm{stack}}$) suffers a second failure mode, \emph{cross-paradigm fold cancellation}: opposing fold shifts across paradigms cancel inside the ensemble average.
Applying the Law of Total Variance directly to retained $K$-fold predictions yields an exact three-way orthogonal ANOVA identity,
\[
  \begin{aligned}
    V_{\mathrm{tot}} &= V_{\mathrm{dis}} + V_{\mathrm{mix\text{-}stack}} + V_{\mathrm{cancel}}, \\
    V_{\mathrm{scaf}} &= V_{\mathrm{mix\text{-}stack}} + V_{\mathrm{cancel}},
  \end{aligned}
\]
which preserves both coherent fold shifts and cancellation energy ($V_{\mathrm{cancel}}{\ge}0$) with zero free parameters, single-query inference, and no retraining.
Equally fundamental is a Delta-Method \emph{aleatoric--epistemic boundary}: calibrated binary probabilities directly encode Bernoulli risk via predictive entropy $H(\hat{p})$, whereas continuous regression lacks any point-prediction variance shortcut, elevating $V_{\mathrm{scaf}}$ as the primary epistemic channel.

Second, \textbf{parsimony versus dynamic routing:} \emph{do expressive feature-conditioned routers fail under scaffold shift merely from high-dimensional overfitting, or because transferable local signal itself is scarce?}
Unaligned experts distort averaging and regularization geometry, while high-dimensional routers risk memorizing training scaffolds~\citep{cruz2018des,yao2023gnnmoce}.
To separate parameter count from intrinsic signal scarcity, we design a controlled complexity ladder anchored by a minimal, provably dimension-free single-parameter \emph{local probe} with smooth reversion to the convex global base $\boldsymbol{w}_0$.

Investigating both questions via \method{} (Figure~\ref{fig:hero}) across 22 TDC-ADMET endpoints and 45 external MoleculeNet assays (42 binary, 3 regression) establishes two cohesive principles:

\textbf{(1) Double blindness, linear synergy, and the aleatoric--epistemic boundary.}
Over a quarter of severe ADMET errors ($26.8\%$ task-mean; $34.5\%$ on Lipophilicity) occur where heterogeneous models closely agree.
Zero-parameter $U_{\mathrm{scaf}}$ cuts risk over disagreement, lifts blind-spot AUROC from $0.635$ to $0.696$ on TDC-22, beats $U_{\mathrm{stack}}$ ($17/22$) and single-expert folds ($18/22$), and sharpens novel-scaffold conformal Interval Scores to $0.940\times$.
Perturbation controls show generic fold spread drives global gain while existing scaffold folds achieve top blind-spot detection ($0.701$) without retraining.
Confirming our boundary analysis, calibrated $H(\hat{p})$ governs global binary risk ($40/42$ external assays), whereas on continuous regression zero-parameter $U_{\mathrm{scaf}}/U_{\mathrm{tot}}$ leads all three external benchmarks ($3/3$; $0.522$ Rel-AURC, $0.799$ blind-spot AUROC, $-19.5\%$ conformal IS on QM7), and nested linear fusion (\emph{Ridge + $U_{\mathrm{scaf}}$}) beats nonlinear CatBoost on TDC-22 blind spots ($0.717$ vs.\ $0.679$) and all five regression metrics ($0.704$ vs.\ $0.664$).

\textbf{(2) Dual parsimony across prediction and uncertainty.}
Across 13 same-pool ensembles, \method{} ranks first on TDC-22 (midrank $3.16$) and MoleculeNet ($86.1\%$), yet attribution shows alignment and convex stacking explain nearly all lift.
Non-negativity supplies valid simplex ANOVA weights at negligible accuracy cost; 2048-bit FP routing collapses ($-19.2\%$); and our dimension-free local probe adds only $+0.02\%$, ruling out high dimensionality as the sole barrier.
Mirroring prediction, linear \emph{Ridge + $U_{\mathrm{scaf}}$} beats nonlinear boosted-tree fusion, making aligned convex stacking plus fold sensitivity (or linear nested-OOF fusion) a parsimonious default.

\section{Related Work}
\label{sec:related}

\textbf{Heterogeneous Molecular Predictors and Shift.}
ADMET modeling spans fingerprint boosted trees~\citep{rogers2010extended,prokhorenkova2018catboost,notwell2023admet}, message-passing networks~\citep{yang2019analyzing}, pretrained graph models~\citep{hu2020strategies,li2023knowledge,zhou2023unimol,klaser2024minimol}, and SMILES transformers~\citep{chithrananda2020chemberta}.
Shift benchmarks such as MoleculeNet~\citep{wu2018moleculenet}, TDC~\citep{huang2021therapeutics}, WILDS~\citep{koh2021wilds}, and DrugOOD~\citep{ji2022drugood} reveal endpoint-dependent paradigm reversals~\citep{deng2023systematic}, TDC leaderboard leakage~\citep{tdc2026critical}, and structural-frontier failures~\citep{zheng2026beyond}.

\textbf{Ensembling and Arbitration.}
Static combiners span stacking~\citep{wolpert1992stacked,breiman1996stacked}, diversity ensembles~\citep{dietterich2000ensemble}, Caruana selection~\citep{caruana2004ensemble}, and AutoGluon~\citep{erickson2020autogluon}; dynamic combiners span MoE~\citep{jacobs1991adaptive,shazeer2017outrageously}, DES-KNN~\citep{cruz2018des}, SMC~\citep{chan2022smc}, GNN-MoCE~\citep{yao2023gnnmoce}, and Omni-Mol~\citep{wang2025omnimol} (Table~\ref{tab:positioning}).
\method{} isolates alignment, convex stacking, local probing, and ANOVA uncertainty on a shared frozen pool.

\textbf{Uncertainty and Conformal Calibration.}
General UQ spans Deep Ensembles~\citep{lakshminarayanan2017simple,fort2019deep}, MC Dropout~\citep{gal2016dropout}, shift calibration~\citep{guo2017calibration,ovadia2019trust}, and epistemic--aleatoric splits~\citep{houlsby2011bayesian,kendall2017uncertainties}; cheminformatics UQ spans AD distances~\citep{sheridan2012three,janet2019quantitative}, evidential nets~\citep{soleimany2021evidential}, censored-label UQ~\citep{svensson2025enhancing}, ensemble spread~\citep{hirschfeld2020uncertainty,scalia2020evaluating}, single-model CV ensembles~\citep{dutschmann2023large}, selective risk~\citep{geifman2017selective}, and conformal intervals~\citep{vovk2005algorithmic,norinder2014introducing,tibshirani2019conformal,romano2019cqr,alvarsson2021predicting,barber2021predictive,gibbs2021adaptive,angelopoulos2023conformal}.
We extend single-model CV spread~\citep{dutschmann2023large} to heterogeneous multi-paradigm ANOVA variance against perturbation, BALD, entropy, and supervised residual baselines.

\section{Mechanistic Framework: Double Blindness, Boundary, and Parsimony}
\label{sec:method}

Let $\mathcal{D}_{\mathrm{tv}} = \{(x_i, y_i)\}_{i=1}^{N}$ be the training-validation set and $\mathcal{D}_{\mathrm{te}}$ the held-out Bemis--Murcko test set.
We partition $\mathcal{D}_{\mathrm{tv}}$ into $K{=}5$ disjoint inner Bemis--Murcko scaffold folds $\{F_1, \dots, F_K\}$ (class-stratified for binary tasks; acyclic molecules receive SMILES keys).
For $M{=}6$ frozen paradigms $\{f_m\}_{m=1}^M$, fold model $f_m^{(k)}$ is trained on $\mathcal{D}_{\mathrm{tv}} \setminus F_k$, emitting OOF predictions $\hat{y}_{i,m}^{\mathrm{oof}} = f_m^{(k(i))}(x_i)$ for $i \in F_{k(i)}$ and test bagged mean $\hat{y}_m(x) = \frac{1}{K}\sum_{k=1}^K f_m^{(k)}(x)$.
All aligners, weights, and scalers are frozen on $\mathcal{D}_{\mathrm{tv}}$ so inference operates strictly per query without batch statistics (Algorithms~\ref{alg:train}--\ref{alg:infer} in Appendix~\ref{app:alg}); all proofs appear in Appendix~\ref{app:proofs} and none implies finite-sample accuracy or coverage guarantees under shift.

\subsection{Three-Way ANOVA Decomposition, Double Blindness, and Conformal Scaling}
\label{sec:stage3}

Given simplex weights $\boldsymbol{w}(x){\in}\Delta^{M-1}$ and aligned fold predictions $\tilde{f}_m^{(k)}(x)$ in a common calibrated output space (calibrated probability for classification, $\log_{10}$-standardized units for Spearman, physical units for MAE), treating $M \sim \boldsymbol{w}(x)$ and $K \sim \mathrm{Unif}\{1,\dots,K\}$ as a two-level mixture decomposes calibrated variance via the Law of Total Variance with zero free parameters and zero batch dependence:
\begin{equation}
  \begin{aligned}
    \underbrace{V_{\mathrm{tot}}(x)}_{\text{Total Variance}}
    &= \underbrace{\sum_{m=1}^M w_m(x)\big(\bar{f}_m(x) - \bar{f}(x)\big)^2}_{\text{Between-Paradigm Disagreement } V_{\mathrm{dis}}(x)} \\
    &\quad + \underbrace{\sum_{m=1}^M w_m(x)\operatorname{Var}_{k=1}^K\!\big(\tilde{f}_m^{(k)}(x)\big)}_{\text{Within-Paradigm Fold Sensitivity } V_{\mathrm{scaf}}(x)},
  \end{aligned}
  \label{eq:anova}
\end{equation}
where $\bar{f}_m(x) = \frac{1}{K}\sum_k \tilde{f}_m^{(k)}(x)$, $\bar{f}(x) = \sum_m w_m(x)\bar{f}_m(x)$, and $U_{(\cdot)}{=}\sqrt{V_{(\cdot)}}$ (with unweighted $w_m{\equiv}1/M$ counterparts).
Importantly, Eq.~(\ref{eq:anova}) differs structurally from the naive fold variance of the final stacked predictor, $U_{\mathrm{stack}}(x){=}\sqrt{\operatorname{Var}_k(\hat{y}^{(k)}(x))}$:

\begin{proposition}[Three-Way ANOVA Identity and Double Blindness]
\label{prop:anova}
For any convex $\boldsymbol{w}(x){\in}\Delta^{M-1}$ and aligned folds $\{\tilde{f}_m^{(k)}(x)\}$, let $d_m^{(k)}(x){=}\tilde{f}_m^{(k)}(x){-}\bar{f}_m(x)$ and $\bar{d}^{(k)}(x){=}\sum_m w_m(x) d_m^{(k)}(x)$. Then Eq.~(\ref{eq:anova}) refines orthogonally into
\begin{equation}
  \begin{aligned}
    V_{\mathrm{scaf}}(x) &= \underbrace{\operatorname{Var}_k\!\Big(\sum_{m=1}^M w_m(x)\tilde{f}_m^{(k)}(x)\Big)}_{V_{\mathrm{mix\text{-}stack}}(x)} \\
    &\quad + \underbrace{\frac{1}{K}\sum_{k=1}^K \sum_{m=1}^M w_m(x)\big(d_m^{(k)}(x){-}\bar{d}^{(k)}(x)\big)^2}_{V_{\mathrm{cancel}}(x) \,\ge\, 0},
  \end{aligned}
  \label{eq:threeway}
\end{equation}
so $V_{\mathrm{tot}}{=}V_{\mathrm{dis}}{+}V_{\mathrm{mix\text{-}stack}}{+}V_{\mathrm{cancel}}$ with all terms non-negative (via $w_m{\ge}0$) and $V_{\mathrm{scaf}}{\ge}V_{\mathrm{mix\text{-}stack}}$. Thus:
\emph{(i)} shared bias $\bar{f}_m(x){=}y{+}\delta(x)$ yields $V_{\mathrm{dis}}{=}0$ while $V_{\mathrm{tot}}{=}V_{\mathrm{scaf}}$ (\emph{agreement blindness});
\emph{(ii)} opposing fold shifts ($\bar{d}^{(k)}{=}0$, $d_m^{(k)}{\neq}0$) yield $V_{\mathrm{mix\text{-}stack}}{=}0$ while $V_{\mathrm{scaf}}{=}V_{\mathrm{cancel}}{>}0$ (\emph{fold-cancellation blindness}).
\end{proposition}

Retaining $V_{\mathrm{cancel}}$ recovers opposing cross-paradigm fold shifts cancelled inside $U_{\mathrm{stack}}$ (tiny $1.4\%$ averaging-order gap; $U_{\mathrm{scaf}}$ leads all denominators, Table~\ref{tab:mechanism_diag}): when holding out fold $F_k$ shifts a tree model upward and a graph model downward on an unfamiliar chemotype, their stacked mean appears stable while $V_{\mathrm{cancel}}$ exposes the masked fragility.
Analyzing Eq.~(\ref{eq:threeway}) across output spaces further predicts a sharp boundary:

\begin{remark}[Aleatoric--Epistemic Boundary]
\label{rem:regime}
On calibrated binary tasks, $\hat{p}{=}\sigma(\hat{z})$ directly encodes Bernoulli aleatoric risk ($\mathbb{E}[\mathbb{I}(\hat{y}{\neq}y){\mid}\hat{p}]{=}\min(\hat{p},1{-}\hat{p})$, monotone in $H(\hat{p})$), and by the Delta Method each expert's probability-space fold variance $\operatorname{Var}_k(\sigma(z_m^{(k)})){\approx}[\bar{p}_m(1{-}\bar{p}_m)]^2\operatorname{Var}_k(z_m^{(k)})$ already couples boundary slope with log-odds fold sensitivity.
Continuous regression has no point-prediction variance shortcut, predicting that calibrated $H(\hat{p})$ governs binary global risk whereas $V_{\mathrm{scaf}}$ (alone or fused linearly with OOF residuals) dominates epistemic regression risk.
\end{remark}

\textbf{Cross-Scaffold Conformal Scaling.}
For MAE intervals $\hat{C}_\alpha(x){=}[\hat{y}(x){\pm}q_\alpha\sigma(x)]$, we compare five fixed-score scalers (alongside frozen MAD AD shift $U_{\mathrm{shift}}$~\citep{rousseeuw1993alternatives}): constant ($1$), Disagreement ($\sigma_0{+}U_{\mathrm{dis}}$), Scaffold-Fold ($\sigma_0{+}U_{\mathrm{scaf}}$), ANOVA Total ($\sigma_0{+}U_{\mathrm{tot}}$), and \method{} Dual ($\sigma_0{+}\exp(0.30\,\mathrm{clip}(U_{\mathrm{dual}},-3,4))$, combining $U_{\mathrm{dis}}$ and AD shift; Appendix~\ref{app:alg}).
Table~\ref{tab:conformal} reserves $\sim 20\%$ disjoint scaffold keys as $\mathcal{D}_{\mathrm{cal}}$ over 3 draws before training (5 non-D-MPNN paradigms, 4 inner folds, $\sigma_0{=}0.25\,\mathrm{med}(|y_i{-}\hat{y}_i^{\mathrm{oof}}|)$ on $\mathcal{D}_{\mathrm{prop}}$), reporting coverage and Interval Score since shift breaks exchangeability (nested cross-conformal in Appendix~\ref{app:conformal}).

\subsection{Task-Aligned Convex Stacking and Simplex Coupling}
\label{sec:stage1}

Proposition~\ref{prop:anova} requires aligned outputs and simplex weights $\boldsymbol{w}(x){\in}\Delta^{M-1}$.
\textbf{Stage~1 (Alignment):} From OOF pairs $\{(\hat{y}_{i,m}^{\mathrm{oof}}, y_i)\}$, we fit a monotone aligner $z_m(x){=}\mathcal{T}_m(\hat{y}_m(x))$ matched to the surrogate loss:
\emph{(i) Classification (AUROC/AUPRC):} Regularized Platt log-odds~\citep{platt1999probabilistic,guo2017calibration}, $z_m(x){=}a_m\operatorname{logit}(\operatorname{clip}(\hat{y}_m(x),\varepsilon,1{-}\varepsilon)){+}b_m$ ($a_m{>}0$, $C{=}10$), forming a Log-Opinion Pool~\citep{genest1986combining} (improving averaging and $L_2$ geometry; vs.\ raw logits in Appendix~\ref{app:perturbation});
\emph{(ii) Spearman:} OOF $\log_{10}$-standardization $z_m(x) = (\log_{10}(\max(\hat{y}_m(x){-}c_m,0){+}1) - \mu_m)/\sigma_m$ ($c_m{=}\min_i\hat{y}_{i,m}^{\mathrm{oof}}$) with matching target transform;
\emph{(iii) MAE:} Physical units ($\mathcal{T}_m{=}\mathrm{id}$).

\textbf{Stage~2 (Convex Global Base):} Following~\citet{breiman1996stacked}, on aligned OOF vectors $\boldsymbol{z}_i{=}[z_1(x_i),\dots,z_M(x_i)]^\top$ we solve
\begin{equation}
  \begin{aligned}
    (b_0, \boldsymbol{\beta}^{\mathrm{glob}}) = \arg\min_{b \in \mathbb{R},\, \boldsymbol{\beta} \ge \boldsymbol{0}}
    &\; \frac{1}{N} \sum_{i=1}^N \ell_{\mathrm{al}}(y_i^{\mathrm{al}}, b + \boldsymbol{\beta}^\top \boldsymbol{z}_i) \\
    &+ \frac{\lambda}{N}\Omega(\boldsymbol{\beta}) + \lambda_{\mathrm{aff}}\Psi(b, \boldsymbol{\beta}),
  \end{aligned}
  \label{eq:global_base}
\end{equation}
where $\ell_{\mathrm{al}}$ is logistic loss (classification), squared error (Spearman), or smooth Huber-$L_1$ ($\delta{=}0.5\sigma_y$, MAE); $\Omega(\boldsymbol{\beta}){=}\|\boldsymbol{\beta}\|_2^2$ (or $\|\boldsymbol{\beta}{-}\frac{1}{M}\boldsymbol{1}\|_2^2$ on MAE); and $\Psi(b,\boldsymbol{\beta}){=}(b/\sigma_y)^2{+}(\sum_m\beta_m{-}1)^2$ on MAE, with $(\lambda,\lambda_{\mathrm{aff}})$ tuned via inner scaffold CV (Appendix~\ref{app:alg}).
Normalizing $\boldsymbol{\beta}^{\mathrm{glob}}{\ge}\boldsymbol{0}$ over active paradigms $\mathcal{A}{=}\{m{:}\beta_m^{\mathrm{glob}}{>}10^{-5}S\}$ ($S{=}\sum_m\beta_m^{\mathrm{glob}}$, $S_{\mathcal{A}}{=}\sum_{m\in\mathcal{A}}\beta_m^{\mathrm{glob}}$) yields simplex prior $w_{0,m}{=}\beta_m^{\mathrm{glob}}/S_{\mathcal{A}}$, coupling Stage~2 directly to Stage-3 non-negative ANOVA weights while guaranteeing simplex stability:

\begin{proposition}[Log-Odds Scale and Simplex Stability]
\label{prop:align}
Under an idealized benchmark of conditionally independent binary experts with calibrated log-odds $z_m(x)$ and informative likelihood ratios, Bayes log-odds has slope $M{>}1$ ($b_0{+}\sum_m z_m$), so any unit-simplex combination incurs strictly higher cross-entropy~\citep{gneiting2007strictly} (whereas shared-library correlation motivates our agreement-blindness analysis). For real targets with $|f_m(x){-}y|{\le}B(x)$, convex combinations preserve $|\sum_m \beta_m f_m(x){-}y|{\le}B(x)$, whereas negative weights can amplify worst-case error by $\Lambda(\boldsymbol{\beta}){=}\sum_m|\beta_m|{>}1$.
\end{proposition}

\subsection{A Dimension-Free Local Routing Probe}
\label{sec:stage2}

When expressive feature-conditioned routers (FP stacking, DES-KNN, GNN-MoCE) trail global stacking under shift, two hypotheses compete: \emph{(a)} high-dimensional overfitting scaling with $d$, or \emph{(b)} scarce transferable local signal across disjoint scaffolds.
To separate them, we build a minimal \emph{local probe} around $\boldsymbol{w}_0$ controlled by one scalar $\tau_{\mathrm{loc}}{\ge}0$ ($\tau_{\mathrm{loc}}{=}0$ recovers $\boldsymbol{w}_0$).
With Morgan ECFP4 Tanimoto $d_{\mathrm{tan}}$, MiniMol cosine $d_{\mathrm{mm}}$, bandwidths $(0.25, 0.15)$, and $\varepsilon{=}10^{-12}$, we define dual-manifold support
\begin{equation}
  \begin{aligned}
    K(x, x_i) &= \exp\!\left(-\frac{d_{\mathrm{tan}}(x, x_i)^2}{2 h_{\mathrm{tan}}^2} - \frac{d_{\mathrm{mm}}(x, x_i)^2}{2 h_{\mathrm{mm}}^2}\right), \\
    N_{\mathrm{eff}}(x) &= \frac{\big(\sum_i K(x, x_i)\big)^2}{\sum_i K(x, x_i)^2 + \varepsilon} \cdot \max_i K(x, x_i),
  \end{aligned}
  \label{eq:kernel}
\end{equation}
summing strictly over OOF references during tuning and $\mathcal{D}_{\mathrm{tv}}$ at test time. From per-expert OOF losses $e_{i,m}$ (mean $\bar{e}_m$, std $s_{e,m}$), James--Stein shrinkage~\citep{efron1973stein} ($\kappa{=}10$) yields shrunk local relative risk
\begin{equation}
  \begin{aligned}
    \hat{r}_m^{\mathrm{loc}}(x) &= \frac{N_{\mathrm{eff}}(x)}{N_{\mathrm{eff}}(x)+\kappa}\cdot\tilde{r}_m(x), \\
    \tilde{r}_m(x) &= \frac{\bar{e}_m^{\mathrm{loc}}(x)-\bar{e}_m}{s_{e,m}},\quad
    \bar{e}_m^{\mathrm{loc}}(x) = \frac{\sum_i K(x,x_i)e_{i,m}}{\sum_i K(x,x_i)+\varepsilon},
  \end{aligned}
  \label{eq:eb_risk}
\end{equation}
and inner scaffold CV selects $\tau_{\mathrm{loc}}{\ge}0$ to tilt weights over $\mathcal{A}$:
\begin{equation}
  \begin{aligned}
    w_m(x) &= \frac{w_{0,m}\exp(-\tau_{\mathrm{loc}}\hat{r}_m^{\mathrm{loc}}(x))}{\sum_{j\in\mathcal{A}} w_{0,j}\exp(-\tau_{\mathrm{loc}}\hat{r}_j^{\mathrm{loc}}(x))}, \\
    \hat{y}(x) &= \mathcal{T}^{-1}\!\Big(b_0 + S_{\mathcal{A}}\sum_{m\in\mathcal{A}} w_m(x) z_m(x)\Big).
  \end{aligned}
  \label{eq:scada_pred}
\end{equation}

\begin{proposition}[Dimension-Free Probe Complexity and Fallback]
\label{prop:fallback}
Fix $\boldsymbol{w}_0$, $S_{\mathcal{A}}$, and bounds $\sup_{x,m}|z_m(x)|{\le}B$, $\sup_{x,m}|\hat{r}_m^{\mathrm{loc}}(x)|{\le}R$. Under an $L$-Lipschitz loss in $b_0{+}S_{\mathcal{A}}\boldsymbol{w}(x)^\top\boldsymbol{z}(x)$, the $1$-parameter local probe ($\tau_{\mathrm{loc}}{\in}[0,\tau_{\max}]$) has Rademacher complexity $\mathcal{O}(L S_{\mathcal{A}} B R \tau_{\max}/\sqrt{N})$ independent of $d$, and obeys
\begin{equation}
  \|\boldsymbol{w}(x) - \boldsymbol{w}_0\|_1 \le 2\tau_{\mathrm{loc}} \frac{N_{\mathrm{eff}}(x)}{N_{\mathrm{eff}}(x) + \kappa} \max_{m \in \mathcal{A}} |\tilde{r}_m(x)|,
  \label{eq:fallback_bound}
\end{equation}
yielding smooth reversion $\lim_{N_{\mathrm{eff}}(x)\to 0} \boldsymbol{w}(x) = \boldsymbol{w}_0$ for bounded $\tilde{r}_m(x)$.
\end{proposition}

Thus negligible empirical lift from Eq.~(\ref{eq:scada_pred}) rules out high dimensionality as the sole barrier to local routing.

\section{Experiments}
\label{sec:exp}

\subsection{Experimental Setup}
\label{sec:setup}

\begin{figure*}[t]
  \centering
  \includegraphics[width=0.65\textwidth]{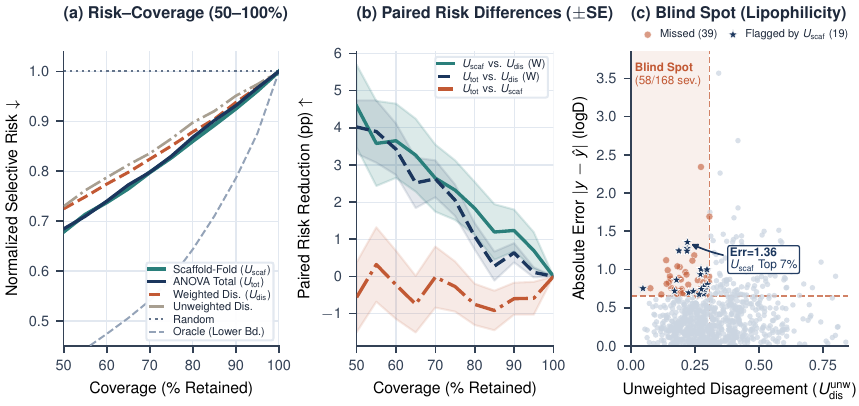}
  \caption{Single-query uncertainty across 22 TDC-ADMET endpoints. (a) Normalized risk--coverage curves over $50$--$100\%$ retention. (b) Paired risk differences ($\pm 1$ SE): $U_{\mathrm{scaf}}$ and $U_{\mathrm{tot}}$ beat $U_{\mathrm{dis}}$ at every coverage $< 100\%$, while $U_{\mathrm{tot}}$ vs.\ $U_{\mathrm{scaf}}$ stays near zero. (c) Lipophilicity ($N{=}840$): $58/168$ ($34.5\%$) severe errors fall below median disagreement ($0.307$), where $U_{\mathrm{scaf}}$ flags $19$ failures (missing $39$) at $30\%$ abstention (annotated: $\text{Err}{=}1.36$, $U_{\mathrm{dis}}^{\mathrm{unw}}{=}0.220$).}
  \label{fig:uncertainty}
\end{figure*}

\textbf{Benchmarks and Expert Pool.}
We evaluate all 22 TDC-ADMET benchmarks~\citep{huang2021therapeutics} ($N{\approx}380$--$10{,}500$; Bemis--Murcko splits; MAE, AUROC, AUPRC, Spearman) plus MoleculeNet~\citep{wu2018moleculenet}: five classification sets (BBBP excluded from external UQ; $100\%$ overlap) and three regression tasks (BACE-pIC50, QM7, FreeSolv; ESOL excluded at $99.1\%$ AqSolDB overlap).
Six frozen paradigms share 5-fold Bemis--Murcko CV ($660$ models on TDC-22):
MapLight~\citep{notwell2023admet} (FP+RDKit$\to$CatBoost),
MapLight-GNN (+300D attribute-masked GIN$\to$CatBoost),
MiniMol~\citep{klaser2024minimol} (512D graph FM$\to$3-seed ResMLP),
ChemBERTa~\citep{chithrananda2020chemberta} (768D SMILES$\to$3-seed ResMLP),
GIN-SSL~\citep{hu2020strategies} (300D context-prediction GIN$\to$3-seed ResMLP), and
Chemprop-RDKit~\citep{yang2019analyzing} (D-MPNN+RDKit); MoleculeNet uses the five non-D-MPNN paradigms.
Twelve baselines share identical OOF/test predictions: Best Single, Fixed Mean/Median, Val-Weighted, Aligned Mean, Caruana~\citep{caruana2004ensemble}, Linear and CatBoost Stacking (base predictions alone or +2048-bit fingerprints), and frozen-expert DES-KNN~\citep{cruz2018des} and GNN-MoCE~\citep{yao2023gnnmoce}.
All aligners, ensemble weights, and uncertainty scalers are frozen on $\mathcal{D}_{\mathrm{tv}}$, ensuring single-query scoring with no test-batch dependence.

\subsection{Exposing Double Blindness: Selective Risk, Linear Synergy, and External Replication}
\label{sec:selective}

\begin{figure*}[t]
  \centering
  \includegraphics[width=0.76\textwidth]{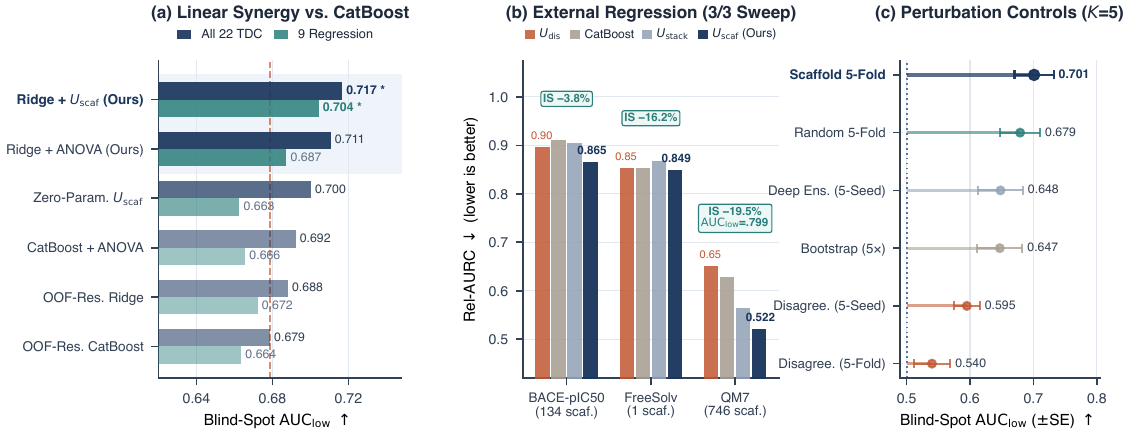}
  \caption{Linear residual fusion, external regression transfer, and perturbation controls. (a) Nested-OOF residual fusion (Table~\ref{tab:nested_oof_comp}): linear \emph{Ridge + $U_{\mathrm{scaf}}$} beats nonlinear CatBoost (dashed line) on blind-spot $\mathrm{AUC}_{\mathrm{low}}$ across all 22 TDC tasks ($0.717$ vs.\ $0.679$, $^*p{=}0.010$) and all 9 regression tasks ($0.704$ vs.\ $0.664$, $^*p{=}0.027$), whereas \emph{CatBoost + ANOVA} stalls. (b) External regression ($3/3$ benchmarks; Table~\ref{tab:molnet_uq}): zero-parameter $U_{\mathrm{scaf}}$ beats $U_{\mathrm{dis}}$, $U_{\mathrm{stack}}$, and CatBoost on every benchmark ($U_{\mathrm{tot}}$ reaches $0.827$ on FreeSolv), and $U_{\mathrm{scaf}}/U_{\mathrm{tot}}$ lower split-conformal Interval Scores ($-3.8\%$ to $-19.5\%$; QM7 $\mathrm{AUC}_{\mathrm{low}}{=}0.799$). (c) Matched $K{=}5$ controls (Table~\ref{tab:perturbation}): existing scaffold folds attain top mean $\mathrm{AUC}_{\mathrm{low}}$ ($0.701$) without retraining.}
  \label{fig:isolation}
\end{figure*}

Figures~\ref{fig:uncertainty}--\ref{fig:isolation} and Table~\ref{tab:selective} evaluate single-query uncertainty in unit-consistent error spaces across all 22 TDC endpoints and 45 external non-TDC MoleculeNet assays.
We report Rel-AURC (selective risk area over $50$--$100\%$ retention divided by full-set risk; $\downarrow$), Red80 ($\%$ risk drop at $80\%$ coverage), overall $\rho$, Sev.@30 (recall of detector-independent top-$20\%$ errors at $30\%$ abstention; random $30.0\%$), and blind-spot metrics $\rho_{\mathrm{low}}, \mathrm{AUC}_{\mathrm{low}}$ inside $U_{\mathrm{dis}}^{\mathrm{unw}} \le \mathrm{med}$ plus a full quantile sweep ($25\%$--$100\%$).

\begin{table}[t]
\caption{Single-query uncertainty across 22 TDC-ADMET endpoints (unit-consistent errors). Top: zero-parameter signals (best \textbf{bolded}); middle ($^\dagger$): supervised OOF-residual baselines; bottom ($^\ddagger$): nested-OOF residual fusion (Table~\ref{tab:nested_oof_comp}; matched-run $U_{\mathrm{scaf}}$ $0.827$/$0.700$), where linear \emph{Ridge + $U_{\mathrm{scaf}}$} beats CatBoost on blind-spot AUC$_{\mathrm{low}}$ ($p{=}0.010$) and all five regression metrics ($0.864$/$0.704$). On 13 binary tasks, $H(\hat{p})$ leads AURC ($0.758$ vs.\ $0.792$). $\rho_{\mathrm{low}}$/AUC$_{\mathrm{low}}$ (21 tasks) evaluate inside $U_{\mathrm{dis}}^{\mathrm{unw}} \le \mathrm{med}$.}
\label{tab:selective}
\vskip 0.03in
\begin{center}
\resizebox{\columnwidth}{!}{\begin{scriptsize}
\setlength{\tabcolsep}{1.8pt}
\begin{tabular}{lcccccc}
\toprule
\textbf{Signal} & \textbf{AURC$\downarrow$} & \textbf{Red80$\uparrow$} & \textbf{$\rho$$\uparrow$} & \textbf{Sev.@30$\uparrow$} & \textbf{$\rho_{\mathrm{low}}$$\uparrow$} & \textbf{AUC$_{\mathrm{low}}$$\uparrow$} \\
\midrule
\textbf{Scaffold-Fold ($U_{\mathrm{scaf}}$)} & \textbf{0.832} & \textbf{+13.9} & \textbf{+0.525} & 55.1 & \textbf{+0.513} & \textbf{0.696} \\
\textbf{ANOVA Total ($U_{\mathrm{tot}}$)} & 0.836 & +13.2 & +0.504 & \textbf{56.7} & +0.427 & 0.694 \\
Unweighted $U_{\mathrm{scaf}}$ & 0.836 & +13.3 & +0.516 & 53.7 & +0.496 & 0.689 \\
Final-Stack ($U_{\mathrm{stack}}$) & 0.841 & +13.5 & +0.453 & 54.1 & +0.415 & 0.676 \\
Best Single Fold & 0.851 & +12.5 & +0.462 & 52.2 & +0.447 & 0.657 \\
Weighted Dis. ($U_{\mathrm{dis}}$) & 0.855 & +12.1 & +0.434 & 52.4 & +0.246 & 0.635 \\
Unweighted Dis. & 0.867 & +10.2 & +0.415 & 51.1 & +0.223 & 0.620 \\
AD Shift ($U_{\mathrm{shift}}$) & 0.948 & +3.0 & +0.194 & 39.6 & +0.169 & 0.591 \\
\midrule
OOF-Res.\ CatBoost$^\dagger$ & 0.818 & +15.5 & +0.534 & 59.4 & +0.456 & 0.686 \\
OOF-Res.\ Ridge$^\dagger$ & 0.847 & +12.8 & +0.513 & 50.9 & +0.466 & 0.686 \\
\midrule
OOF-Res.\ CatBoost$^\ddagger$ (nested) & \textbf{0.813} & \textbf{+15.9} & +0.555 & 56.9 & +0.481 & 0.679 \\
\textbf{OOF-Res.\ Ridge + ANOVA}$^\ddagger$ & 0.816 & +15.6 & \textbf{+0.575} & 56.4 & +0.543 & 0.711 \\
\textbf{OOF-Res.\ Ridge + $U_{\mathrm{scaf}}$}$^\ddagger$ & 0.817 & +15.4 & +0.572 & \textbf{57.0} & \textbf{+0.551} & \textbf{0.717} \\
\midrule
Random / \textit{Oracle} & 1.000/.627 & 0/+35.6 & 0/1.00 & 30/100 & 0/1.00 & .50/1.00 \\
\bottomrule
\end{tabular}
\end{scriptsize}}
\end{center}
\end{table}

\textbf{1. Zero-parameter $U_{\mathrm{scaf}}$ exposes agreement blindness and fold cancellation.}
Across TDC-22, $26.8\%$ task-mean ($22.9\%$ pooled, $753/3{,}285$; $34.5\%$ on Lipophilicity, Figure~\ref{fig:uncertainty}(c)) of severe errors fall below median disagreement.
Zero-parameter $U_{\mathrm{scaf}}$ lowers full-set Rel-AURC over disagreement (unweighted $20/22$, $0.836$ vs.\ $0.867$, one-sided $p{=}6.0{\times}10^{-5}$; weighted $17/22$, $0.832$ vs.\ $0.855$, $p{=}1.4{\times}10^{-3}$), lifts $\rho$ ($0.434{\to}0.525$, $19/22$), and inside high-agreement blind spots raises $\mathrm{AUC}_{\mathrm{low}}$ ($0.635{\to}0.696$, $18/21$, $p{=}2.1{\times}10^{-3}$) and $\rho_{\mathrm{low}}$ ($0.246{\to}0.513$, $20/22$, $p{=}2.4{\times}10^{-6}$), outperforming disagreement across all five cutoffs $q{\in}\{25\%,33\%,50\%,67\%,100\%\}$ (Table~\ref{tab:mechanism_diag}, $5/5$ AUROC).
Because $U_{\mathrm{dis}}^{\mathrm{unw}}{\le}Q_q$ restricts $U_{\mathrm{dis}}$'s range (inflating $\rho_q$ ratios from $1.21\times$ at $100\%$ to $2.09\times$ at $50\%$), full-set metrics and non-range-restricted rivals provide the unbiased anchor: consistent with $V_{\mathrm{cancel}}{\ge}0$ (Proposition~\ref{prop:anova}), $U_{\mathrm{scaf}}$ beats post-stacking $U_{\mathrm{stack}}$ on $17/22$ Rel-AURC ($0.832$ vs.\ $0.841$, $p{=}0.034$) and $19/22$ $\rho_{\mathrm{low}}$ ($0.513$ vs.\ $0.415$, $p{=}8.4{\times}10^{-4}$), Best Single Fold ($18/22$, $p{=}1.3{\times}10^{-3}$), BALD MI ($0.792$ vs.\ $0.822$), and 1-NN AD distances ($0.947$--$0.960$; Tables~\ref{tab:selective}, \ref{tab:uq_extra}), while $U_{\mathrm{tot}}$ leads unsupervised Sev.@30 ($56.7\%$).

\textbf{2. Linear residual synergy beats nonlinear CatBoost.}
While standalone $U_{\mathrm{scaf}}$ leads all zero-parameter signals, supervised OOF-residual CatBoost lowers global Rel-AURC ($0.818$, Table~\ref{tab:selective}).
Under nested 4-fold OOF cross-validation (Table~\ref{tab:selective} bottom, Table~\ref{tab:nested_oof_comp}, Figure~\ref{fig:isolation}(a); matched-run $U_{\mathrm{scaf}}$ $0.827$/$0.700$), adding inner-fold ANOVA features to linear out-of-fold residual Ridge (\emph{Ridge + ANOVA}) improves all five TDC-22 metrics (AURC $0.843{\to}0.816$, $18/22$, two-sided $p{=}5.9{\times}10^{-4}$; $\mathrm{AUC}_{\mathrm{low}}$ $0.688{\to}0.711$, $15/21$, $p{=}0.018$).
Even simpler equal OOF-standardized fusion (\emph{Ridge + $U_{\mathrm{scaf}}$}) matches 250-tree CatBoost globally ($0.817$ vs.\ $0.813$, $13/22$), beats CatBoost significantly on blind-spot $\mathrm{AUC}_{\mathrm{low}}$ ($0.717$ vs.\ $0.679$, $15/21$, $p{=}0.010$) and $\rho_{\mathrm{low}}$ ($+0.551$ vs.\ $+0.481$, $p{=}0.046$), and leads all five metrics on the nine regression endpoints (AURC $0.864$ vs.\ $0.882$ CatBoost [$p{=}0.039$]; $\mathrm{AUC}_{\mathrm{low}}$ $0.704$ vs.\ $0.672$ Ridge [$8/9$, $p{=}0.027$], $0.664$ CatBoost [$7/9$, $p{=}0.027$], and $0.663$ $U_{\mathrm{scaf}}$ [$9/9$, $p{=}0.0039$]).
Conversely, \emph{CatBoost + ANOVA} does not improve global AURC ($0.813{\to}0.817$, $p{=}0.14$), echoing Stage-2 parsimony.

\textbf{3. External replication across 45 non-TDC assays.}
Figure~\ref{fig:isolation}(b) and Table~\ref{tab:molnet_uq} validate our pipeline on three external regression benchmarks (BACE-pIC50: $134$ scaffolds, $1.5\%$ overlap; QM7: $746$ scaffolds, $7.1\%$; FreeSolv: $1$ test scaffold, $87.1\%$ AqSolDB molecule overlap, hydration target; ESOL excluded at $99.1\%$) and 42 non-TDC MoleculeNet binary assays (BACE, ClinTox, SIDER, Tox21; BBBP excluded).
On all three external regression sets ($3/3$), zero-parameter $U_{\mathrm{scaf}}$ (and $U_{\mathrm{tot}}$) beats \emph{every} epistemic and supervised rival including CatBoost (BACE-pIC50 $0.865$ vs.\ $0.897$--$0.928$; FreeSolv $0.849$ [$U_{\mathrm{tot}}$ $0.827$] vs.\ $0.853$--$0.868$; QM7 $0.522$ [$\mathrm{AUC}_{\mathrm{low}}$ $0.799$] vs.\ $0.564$--$0.664$ [$0.616$--$0.714$]) and lowers 3-seed split-conformal 90\% Interval Scores on all three ($0.962\times$, $0.838\times$, $0.805\times$ vs.\ $1.022\times, 1.041\times, 0.854\times$).
Across the 42 binary assays, $U_{\mathrm{scaf}}$ beats every epistemic rival ($U_{\mathrm{dis}}$ $33/42$, $p{=}8.9{\times}10^{-5}$; Best Single Fold $32/42$, $p{=}4.0{\times}10^{-4}$; BALD MI $32/42$, $p{=}2.1{\times}10^{-4}$; $U_{\mathrm{stack}}$ $28/42$) and CatBoost on Sev.@30 ($58.7\%$ vs.\ $54.2\%$, $p{=}0.030$). Under dataset-level hierarchical bootstrap (Table~\ref{tab:molnet_uq}), gains over $U_{\mathrm{dis}}$ hold for $U_{\mathrm{tot}}$ AURC ($P_{>0}{=}0.998$), $U_{\mathrm{scaf}}$ Sev.@30 ($+5.2$~pp macro), and macro $\mathrm{AUC}_{\mathrm{low}}$ ($0.766$ vs.\ $0.564$), while the 4-dataset AURC interval for $U_{\mathrm{scaf}}$ includes zero.

\textbf{4. Mechanism controls and aleatoric--epistemic boundary.}
Two targeted controls dissect how $U_{\mathrm{scaf}}$ works and where its boundary lies.
(i) \emph{Perturbation isolation} (Figure~\ref{fig:isolation}(c); Table~\ref{tab:perturbation}): retraining four paradigms across five $K{=}5$ protocols confirms every within-paradigm signal beats disagreement globally ($0.833$ Bootstrap, $0.838$ Scaffold, $0.840$ Random, $0.843$ Deep Ensemble vs.\ $0.862$--$0.876$; Scaffold vs.\ disagreement $18/22$, $p{=}4.1{\times}10^{-4}$), while reusing existing scaffold-CV folds attains top mean $\mathrm{AUC}_{\mathrm{low}}$ ($0.701$, beating Bootstrap $0.647$ [$14/21$, $p{=}7.9{\times}10^{-3}$] and Deep Ensembles $0.648$, with non-significant edges over Random $0.679$ [$12/21$, $p{=}0.281$] and 3-neural MC Dropout $0.682$ vs.\ $0.680$ [$p{=}0.659$]; MiniMol $K{\in}\{3,5,10\}$: $0.631{\to}0.682{\to}0.685$).
(ii) \emph{Binary aleatoric boundary} (Remark~\ref{rem:regime}; Table~\ref{tab:nested_oof_comp}B): on 13 binary TDC tasks, calibrated $H(\hat{p})$ leads soft-$|y{-}\hat{p}|$ ($0.754$ vs.\ $0.789$), 0--1 risk ($0.586$ vs.\ $0.666$; AUROC $0.785$ vs.\ $0.742$), and $40/42$ external binary tasks, while zero-parameter MacKay probit $H_{\mathrm{scaf}}$ is neutral ($0.7539$ vs.\ $0.7540$; NLL $0.4169$ vs.\ $0.4159$, $p{=}0.027$) and logit-space $U_{\mathrm{scaf}}^{(z)}$ drops to $0.792$, confirming calibrated $\hat{p}(1{-}\hat{p})$ governs binary aleatoric risk.

\subsection{Point-Prediction Benchmark and Parsimonious Attribution}
\label{sec:main_res}

\begin{figure*}[t]
  \centering
  \includegraphics[width=0.685\textwidth]{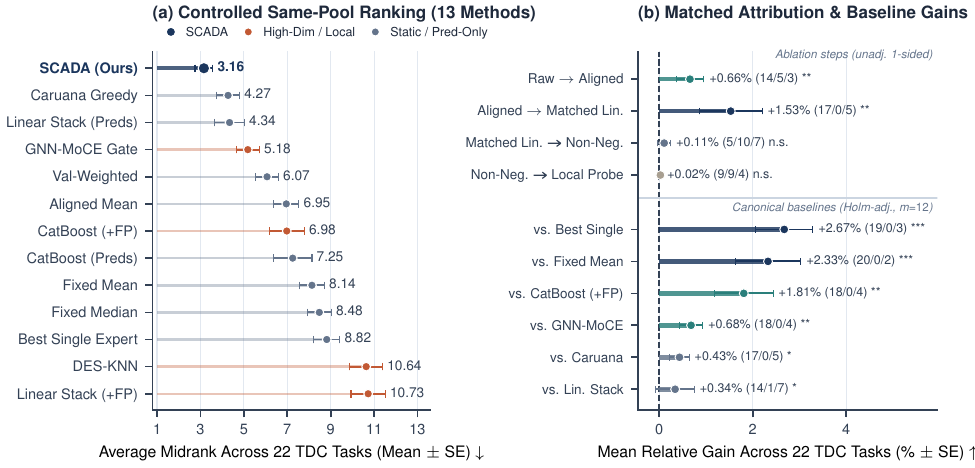}
  \caption{Controlled same-pool benchmark across 22 TDC-ADMET endpoints. (a) Average midrank ($\pm$SE) over 13 methods sharing base predictions (DES-KNN and GNN-MoCE are frozen-expert adaptations): \method{} ranks first ($3.16 \pm 0.41$). (b) Matched ablation (top; one-sided Wilcoxon; \emph{Non-Neg.}: convex base; \emph{Local Probe}: 1-parameter local probe) and baseline gains (bottom; Holm--Bonferroni $m{=}12$: $^*p_{\mathrm{Holm}}{<}0.05$, $^{**}{<}0.01$, $^{***}{<}0.001$).}
  \label{fig:benchmark}
\end{figure*}

Figure~\ref{fig:benchmark} and Table~\ref{tab:wilcoxon} summarize TDC-22 point prediction (full tables in Appendix~\ref{app:full_tdc}).
Across 13 same-pool methods, \method{} attains top midrank ($3.16 \pm 0.41$) with one-sided Holm gains over all 12 baselines ($p_{\mathrm{Holm}} \le 0.041$; $9/12$ two-sided, with $+0.34\%$ over Linear Stack (Preds), $p_{\mathrm{Holm}}^{\mathrm{2s}}{=}0.082$) and top MoleculeNet AUROC ($86.10\%$; $84.03\%$ excluding BBBP vs.\ $83.83\%$ Linear Stacking, Table~\ref{tab:molnet}).

\begin{table}[t]
\caption{Controlled same-pool comparison of \textsc{SCADA} (midrank 3.16$\pm$0.41 across 13 methods) vs.\ 12 canonical baselines on TDC-22: Win/Tie/Loss, mean relative gain (\%), one-sided Wilcoxon $p$, and Holm--Bonferroni $p_{\mathrm{Holm}}$ ($9/12$ remain significant under two-sided Holm at $\alpha{=}0.05$; Caruana, CatBoost (Preds), and Linear Stack (Preds) yield $p_{\mathrm{Holm}}^{\mathrm{2s}}{=}0.060, 0.060, 0.082$).}
\label{tab:wilcoxon}
\vskip 0.04in
\begin{center}
\begin{scriptsize}
\setlength{\tabcolsep}{2.7pt}
\begin{tabular}{lcccc}
\toprule
\textbf{Baseline} & \textbf{W/T/L} & \textbf{Rel. $\Delta$} & \textbf{$p$} & \textbf{$p_{\mathrm{Holm}}$} \\
\midrule
Best Single Expert & 19/0/3 & +2.67\% & 1.67e-05 & \textbf{1.67e-04} \\
Fixed Mean & 20/0/2 & +2.33\% & 1.07e-04 & \textbf{8.53e-04} \\
Fixed Median & 20/0/2 & +2.41\% & 1.03e-05 & \textbf{1.13e-04} \\
Val-Weighted & 18/0/4 & +1.12\% & 2.96e-03 & \textbf{0.012} \\
Aligned Mean & 18/0/4 & +1.66\% & 2.52e-04 & \textbf{1.77e-03} \\
Caruana Greedy & 17/0/5 & +0.43\% & 0.010 & \textbf{0.031} \\
Linear Stack (Preds) & 14/1/7 & +0.34\% & 0.041 & \textbf{0.041} \\
Linear Stack (+FP) & 19/0/3 & +19.18\% & 7.87e-06 & \textbf{9.44e-05} \\
CatBoost (Preds) & 16/1/5 & +3.05\% & 0.013 & \textbf{0.031} \\
CatBoost (+FP) & 18/0/4 & +1.81\% & 1.25e-03 & \textbf{6.58e-03} \\
DES-KNN (Adapt.) & 19/0/3 & +6.53\% & 2.10e-05 & \textbf{1.89e-04} \\
GNN-MoCE (Adapt.) & 18/0/4 & +0.68\% & 1.10e-03 & \textbf{6.58e-03} \\
\bottomrule
\end{tabular}
\end{scriptsize}
\end{center}
\end{table}

\textbf{Sequential attribution and parsimony principle.}
Under identical aligned inputs, objectives, and inner CV (Figure~\ref{fig:benchmark}(b)):
(i) \emph{Stage-1 alignment} lifts raw averaging by $+0.66\%$ ($14/5/3$, $p{=}4.7{\times}10^{-3}$); on the 13 binary tasks (Table~\ref{tab:mechanism_diag}), Platt stacking ($0.8244$) beats raw-probability stacking ($0.8211$, $11/13$, $p{=}0.033$) with a non-significant edge over raw-logit stacking ($0.8219$, $+0.42\%$, $p{=}0.17$), reflecting calibration and $L_2$ geometry.
(ii) \emph{Global stacking} drives the largest lift: $+1.53\%$ for matched linear ($17/0/5$, $p{=}2.3{\times}10^{-3}$) and $+1.64\%$ for Global Non-Neg.\ stacking ($18/0/4$, $p{=}3.5{\times}10^{-4}$).
(iii) \emph{Limits of local routing:} non-negativity ($+0.11\%$, two-sided $p{=}0.42$) adds negligible point lift while enabling simplex ANOVA weights, and our dimension-free 1-parameter local probe adds only $+0.024\%$ ($p{=}0.27$), ruling out high dimensionality ($d$) as the sole reason 2048-bit FP Linear Stacking collapses (midrank $4.34{\to}10.73$; $+19.18\%$, $p_{\mathrm{Holm}}{=}9.4{\times}10^{-5}$) and confirming that transferable local signal is scarce under scaffold shift.
4-way coupling (Table~\ref{tab:uq_extra}) confirms \emph{Global Non-Neg.\ + Weighted $U_{\mathrm{scaf}}$} ($0.833$, $\mathrm{AUC}_{\mathrm{low}}{=}0.696$) matches full \method{} as our parsimonious default.

\subsection{Independent Split Conformal Calibration and Deployment Cost}
\label{sec:conformal_fallback}

\begin{table*}[t]
\caption{Fixed-score independent-scaffold split conformal 90\% intervals on the five TDC MAE tasks (5 non-D-MPNN paradigms; 4 inner folds; 3 stratified 20\% disjoint scaffold-key draws; $n_{\mathrm{cal}}/s_{\mathrm{cal}}$: calibration molecules/keys, $\sigma_0$ fit on $\mathcal{D}_{\mathrm{prop}}$; parentheses: 3-draw SD). Shift breaks exchangeability (LD50 under-covers; Caco-2 conservative).}
\label{tab:conformal}
\vskip 0.05in
\begin{center}
\begin{scriptsize}
\setlength{\tabcolsep}{4.0pt}
\begin{tabular}{l|cc|cc|cc|cc|cc}
\toprule
 & \multicolumn{2}{c|}{\textbf{Absolute}} & \multicolumn{2}{c|}{\textbf{Disagree.}} & \multicolumn{2}{c|}{\textbf{Scaf-Fold ($U_{\mathrm{scaf}}$)}} & \multicolumn{2}{c|}{\textbf{ANOVA Tot. ($U_{\mathrm{tot}}$)}} & \multicolumn{2}{c}{\textbf{SCADA Dual}} \\
\textbf{Task} ($n_{\mathrm{cal}}/s_{\mathrm{cal}}$) & Nov. & IS$\downarrow$ & Nov. & IS$\downarrow$ & Nov. & IS$\downarrow$ & Nov. & IS$\downarrow$ & Nov. & IS$\downarrow$ \\
\midrule
Caco-2 (150/81) & 96.2 & \textbf{1.50} & 96.2 & 1.67 & 92.9 & 1.52 & 96.2 & 1.51 & 96.8 & 1.68 \\
Lipo. (678/387) & 86.0 & 2.54 & 88.8 & 2.69 & 84.6 & 2.51 & 88.0 & 2.48 & 92.4 & \textbf{2.40} \\
Solub. (1792/853) & 85.3 & 4.67 & 85.8 & 4.76 & 86.3 & 4.42 & 85.6 & 4.47 & 87.8 & \textbf{4.36} \\
PPBR (448/190) & 90.2 & 58.84 & 90.4 & 54.10 & 91.5 & 51.51 & 90.4 & \textbf{50.69} & 90.9 & 56.07 \\
LD50 (1375/628) & 72.8 & 4.35 & 73.8 & 4.54 & 75.3 & \textbf{4.03} & 74.2 & 4.26 & 77.6 & 4.07 \\
\midrule
\textbf{Mean / Whole-IS} & 86.1(1.3) & 1.000$\times$ & 87.0(0.9) & 1.031$\times$ & 86.1(0.9) & \textbf{0.950$\times$} & 86.9(0.7) & 0.957$\times$ & \textbf{89.1}(1.5) & 0.978$\times$ \\
\textbf{All-Cov / Nov-IS} & 90.7 & 1.000$\times$ & 89.8 & 1.074$\times$ & 90.5 & \textbf{0.940$\times$} & 90.3 & 0.982$\times$ & 90.6 & 1.036$\times$ \\
\bottomrule
\end{tabular}
\end{scriptsize}
\end{center}
\end{table*}

Table~\ref{tab:conformal} reports fixed-score independent-scaffold split conformal intervals on the five MAE endpoints (nested cross-conformal and fallback curves in Appendix~\ref{app:conformal}).
All scalers achieve $\sim 90\%$ whole-test coverage ($89.8$--$90.7\%$) while exposing shift heterogeneity (LD50 novel $72.8\%{\to}77.6\%$, Caco-2 $92.9$--$96.8\%$), confirming holdout does not restore exchangeability.
Zero-parameter $U_{\mathrm{scaf}}$ achieves the lowest Interval Score overall ($0.950\times$) and on novel scaffolds ($0.940\times$, vs.\ $1.031\times$/$1.074\times$ Disagreement) at equal novel coverage ($86.1\%$), whereas \method{} Dual ($U_{\mathrm{dis}}$+AD shift) raises novel coverage closest to nominal ($89.1{\pm}1.5\%$, whole IS $0.978\times$) at higher novel IS ($1.036\times$).

\textbf{Fallback, Sensitivity, and Cost.}
In the lowest-support octile ($N_{\mathrm{eff}}{=}1.45$), mean $\|\boldsymbol{w}(x){-}\boldsymbol{w}_0\|_1$ drops to $0.007$ (Figure~\ref{fig:conformal_fallback}(b)); sweeping $\kappa$, $\gamma$, and bandwidths shifts 22-task means by $<0.002$ and Rel-AURC by $<0.0006$ (Tables~\ref{tab:controls_extra}, \ref{tab:kappa}).
Cached arbitration takes $7.29$~ms single ($0.062$~ms/mol batched), with end-to-end throughput $\sim 25$--$30$~ms/mol on one GPU (featurization $15.1$, 5-fold inference $0.21$~ms/mol; Appendix~\ref{app:compute}).

\section{Broader Significance, Limitations, and Conclusion}
\label{sec:conclusion}

\textbf{Implications and Deployment Guide.}
Our findings isolate two transferable hypotheses for group-shifted scientific ML (clinical cohorts, genomics, materials):
(i) \emph{cross-architecture consensus and post-stacking fold variance both mask OOD fragility} ($V_{\mathrm{dis}}{\approx}0$, $V_{\mathrm{cancel}}{>}0$), exposed without retraining by Proposition~\ref{prop:anova} and linearly synergistic with OOF residuals on regression;
(ii) \emph{dual parsimony governs prediction and uncertainty under shift}: convex stacking beats expressive routers, and linear \emph{Ridge + $U_{\mathrm{scaf}}$} beats nonlinear \emph{CatBoost + ANOVA}.
In medicinal chemistry, flagging high-$U_{\mathrm{scaf}}$ compounds inside low-disagreement zones targets \emph{false reassurance} alongside censored-assay UQ~\citep{svensson2025enhancing} and frontier tests~\citep{zheng2026beyond}: practically, pair $H(\hat{p})$ with $U_{\mathrm{scaf}}$ on binary tasks, \emph{Global Non-Neg.\ + $U_{\mathrm{scaf}}$} (or \emph{Ridge + $U_{\mathrm{scaf}}$}) on regression, and $U_{\mathrm{scaf}}$ (Interval Score) or \method{} Dual (novel coverage) for intervals.

\textbf{Limitations.}
Evidence spans single Bemis--Murcko splits on small molecules (Tox21/FreeSolv tests are single-scaffold; FreeSolv shares $87.1\%$ AqSolDB molecules); repeated splits, structural-frontier, non-molecular shifts, and jointly trained MoE routers remain untested.
Fold sensitivity is an empirical proxy: shared fold bias yields zero $V_{\mathrm{dis}}$ and $V_{\mathrm{scaf}}$, scaffold vs.\ random 5-fold $\mathrm{AUC}_{\mathrm{low}}$ ($0.701$ vs.\ $0.679$) is non-significant ($p{=}0.281$), and calibrated $H(\hat{p})$ leads binary global risk (probit $H_{\mathrm{scaf}}$ is neutral).
$V_{\mathrm{scaf}}$ omits assay noise, split conformal under-covers LD50/FreeSolv, and fold retention adds storage/latency; adaptive conformal tracking~\citep{gibbs2021adaptive} remains future work.

\textbf{Conclusion.}
We diagnosed double blindness ($V_{\mathrm{dis}}{\approx}0$, $V_{\mathrm{cancel}}{>}0$), formalized its aleatoric--epistemic boundary, and established dual parsimony via a dimension-free local probe and linear residual fusion.
Across TDC-ADMET and MoleculeNet, aligned convex stacking paired with zero-parameter fold sensitivity (\emph{Global Non-Neg.\ + $U_{\mathrm{scaf}}$}) or linear nested-OOF fusion (\emph{Ridge + $U_{\mathrm{scaf}}$}) exposes blind spots and tightens conformal intervals without fragile routers.

\clearpage
\section*{AI Use Statement}
AI coding and writing assistants were used during development to help draft auxiliary experiment and plotting scripts, support routine data-analysis utilities and literature search, and refine manuscript phrasing. All experimental protocols, modeling choices, statistical analyses, and scientific claims were designed and verified by the authors; all generated scripts and statistical results were verified by the authors, and all citations were checked against the original publications.

\section*{Impact Statement}
This work advances reliability-aware ensembling and uncertainty estimation for molecular property prediction under scaffold distribution shift. In early-stage drug discovery, flagging high-error risk on unfamiliar chemical series, especially when heterogeneous models agree, can help medicinal chemists prioritize assays, reduce wasted synthesis on toxic or poorly soluble scaffolds, and avoid prematurely discarding viable novel compounds. At the same time, fold-sensitivity scores and cross-scaffold conformal intervals remain empirical proxies rather than safety guarantees: under severe structural shift (such as acute toxicity endpoints), over-reliance on automated uncertainty estimates without wet-lab validation could misallocate resources or overlook safety liabilities. Accordingly, \method{} is intended for human-in-the-loop experimental prioritization rather than stand-alone safety decisions.

\bibliography{ref}

@article{huang2021therapeutics,
  title={Therapeutics Data Commons: Machine Learning Datasets and Tasks for Drug Discovery and Development},
  author={Huang, Kexin and Fu, Tianfan and Gao, Wenhao and Zhao, Yue and Roohani, Yusuf and Leskovec, Jure and Coley, Connor W and Xiao, Cao and Sun, Jimeng and Zitnik, Marinka},
  journal={Advances in Neural Information Processing Systems (NeurIPS) Datasets and Benchmarks Track},
  year={2021}
}

@article{wu2018moleculenet,
  title={{MoleculeNet}: a benchmark for molecular machine learning},
  author={Wu, Zhenqin and Ramsundar, Bharath and Feinberg, Evan N and Gomes, Joseph and Geniesse, Caleb and Pappu, Aneesh S and Leswing, Karl and Pande, Vijay},
  journal={Chemical Science},
  volume={9},
  number={2},
  pages={513--530},
  year={2018}
}

@article{ferreira2019admet,
  title={{ADMET} modeling approaches in drug discovery},
  author={Ferreira, Leonardo LG and Andricopulo, Adriano D},
  journal={Drug Discovery Today},
  volume={24},
  number={5},
  pages={1157--1165},
  year={2019}
}

@article{bemis1996properties,
  title={The properties of known drugs. 1. Molecular frameworks},
  author={Bemis, Guy W and Murcko, Mark A},
  journal={Journal of Medicinal Chemistry},
  volume={39},
  number={15},
  pages={2887--2893},
  year={1996}
}

@article{yang2019analyzing,
  title={Analyzing learned molecular representations for property prediction},
  author={Yang, Kevin and Swanson, Kyle and Jin, Wengong and Coley, Connor and Eiden, Philipp and Gao, Hua and Guzman-Perez, Angel and Hopper, Timothy and Kelley, Brian and Mathea, Miriam and others},
  journal={Journal of Chemical Information and Modeling},
  volume={59},
  number={8},
  pages={3370--3388},
  year={2019}
}

@article{notwell2023admet,
  title={{ADMET} property prediction through combinations of molecular fingerprints},
  author={Notwell, James H and Wood, Michael W},
  journal={arXiv preprint arXiv:2310.00174},
  year={2023}
}

@inproceedings{klaser2024minimol,
  title={{MiniMol}: A Parameter-Efficient Foundation Model for Molecular Learning},
  author={Kl{\"a}ser, Kerstin and Banaszewski, B{\l}a{\.z}ej and Maddrell-Mander, Samuel and McLean, Callum and M{\"u}ller, Luis and Parviz, Ali and Huang, Shenyang and Fitzgibbon, Andrew W},
  booktitle={ICML Workshop on Efficient and Accessible Foundation Models for Biological Discovery},
  year={2024}
}

@article{chithrananda2020chemberta,
  title={{ChemBERTa}: large-scale self-supervised pretraining for molecular property prediction},
  author={Chithrananda, Seyone and Grand, Gabriel and Ramsundar, Bharath},
  journal={arXiv preprint arXiv:2010.09885},
  year={2020}
}

@inproceedings{hu2020strategies,
  title={Strategies for Pre-training Graph Neural Networks},
  author={Hu, Weihua and Liu, Bowen and Gomes, Joseph and Zitnik, Marinka and Liang, Percy and Pande, Vijay and Leskovec, Jure},
  booktitle={International Conference on Learning Representations (ICLR)},
  year={2020}
}

@article{yao2023gnnmoce,
  title={Enhancing Molecular Property Prediction via Mixture of Collaborative Experts},
  author={Yao, Xu and Liang, Shuang and Han, Songqiao and Huang, Hailiang},
  journal={arXiv preprint arXiv:2312.03292},
  year={2023}
}

@inproceedings{chan2022smc,
  title={Synthetic Model Combination: An Instance-Wise Approach to Unsupervised Ensemble Learning},
  author={Chan, Alex J and van der Schaar, Mihaela},
  booktitle={Advances in Neural Information Processing Systems (NeurIPS)},
  volume={35},
  year={2022}
}

@inproceedings{wang2025omnimol,
  title={{Omni-Mol}: Multitask Molecular Model for Any-to-any Modalities},
  author={Hu, Chengxin and Li, Hao and Yuan, Yihe and Song, Zezheng and Zhao, Chenyang and Wang, Haixin},
  booktitle={Advances in Neural Information Processing Systems (NeurIPS)},
  year={2025}
}

@article{tdc2026critical,
  title={An End-User Audit of Reproducibility, Data Leakage, and Overfitting of the Top-Ranked {ADMET} Prediction Models in {TDC} Leaderboards},
  author={Koleiev, Ihor and Stratiichuk, Roman and Shevchuk, Nazar and Melnychenko, Mykola and Nyporko, Oleksiy and Todoryshyn, Daniil and Husak, Vladyslav and Starosyla, Sergii and Yesylevskyy, Semen and Nafiiev, Alan},
  journal={Journal of Chemical Information and Modeling},
  year={2026}
}

@article{wolpert1992stacked,
  title={Stacked generalization},
  author={Wolpert, David H},
  journal={Neural Networks},
  volume={5},
  number={2},
  pages={241--259},
  year={1992}
}

@inproceedings{caruana2004ensemble,
  title={Ensemble selection from libraries of models},
  author={Caruana, Rich and Niculescu-Mizil, Alexandru and Crew, Geoff and Ksikes, Alex},
  booktitle={International Conference on Machine Learning (ICML)},
  pages={18},
  year={2004}
}

@article{cruz2018des,
  title={Dynamic classifier selection: Recent advances and perspectives},
  author={Cruz, Rafael MO and Sabourin, Robert and Cavalcanti, George DC},
  journal={Information Fusion},
  volume={41},
  pages={195--216},
  year={2018}
}

@article{jacobs1991adaptive,
  title={Adaptive mixtures of local experts},
  author={Jacobs, Robert A and Jordan, Michael I and Nowlan, Steven J and Hinton, Geoffrey E},
  journal={Neural Computation},
  volume={3},
  number={1},
  pages={79--87},
  year={1991}
}

@inproceedings{shazeer2017outrageously,
  title={Outrageously Large Neural Networks: The Sparsely-Gated Mixture-of-Experts Layer},
  author={Shazeer, Noam and Mirhoseini, Azalia and Maziarz, Krzysztof and Davis, Andy and Le, Quoc and Hinton, Geoffrey and Dean, Jeff},
  booktitle={International Conference on Learning Representations (ICLR)},
  year={2017}
}

@article{erickson2020autogluon,
  title={{AutoGluon-Tabular}: Robust and Accurate {AutoML} for Structured Data},
  author={Erickson, Nick and Mueller, Jonas and Shirkov, Alexander and Zhang, Hang and Larroy, Pedro and Li, Mu and Smola, Alexander},
  journal={arXiv preprint arXiv:2003.06505},
  year={2020}
}

@inproceedings{prokhorenkova2018catboost,
  title={{CatBoost}: unbiased boosting with categorical features},
  author={Prokhorenkova, Liudmila and Gusev, Gleb and Vorobev, Aleksandr and Dorogush, Anna Veronika and Gulin, Andrey},
  booktitle={Advances in Neural Information Processing Systems (NeurIPS)},
  volume={31},
  year={2018}
}

@inproceedings{guo2017calibration,
  title={On calibration of modern neural networks},
  author={Guo, Chuan and Pleiss, Geoff and Sun, Yu and Weinberger, Kilian Q},
  booktitle={International Conference on Machine Learning (ICML)},
  pages={1321--1330},
  year={2017}
}

@incollection{platt1999probabilistic,
  title={Probabilities for {SV} Machines},
  author={Platt, John C},
  booktitle={Advances in Large Margin Classifiers},
  editor={Smola, Alexander J and Bartlett, Peter L and Sch{\"o}lkopf, Bernhard and Schuurmans, Dale},
  pages={61--73},
  publisher={MIT Press},
  year={2000}
}

@article{genest1986combining,
  title={Combining probability distributions: A critique and an annotated bibliography},
  author={Genest, Christian and Zidek, James V},
  journal={Statistical Science},
  volume={1},
  number={1},
  pages={114--135},
  year={1986}
}

@inproceedings{tibshirani2019conformal,
  title={Conformal prediction under covariate shift},
  author={Tibshirani, Ryan J and Foygel Barber, Rina and Candes, Emmanuel and Ramdas, Aaditya},
  booktitle={Advances in Neural Information Processing Systems (NeurIPS)},
  volume={32},
  year={2019}
}

@article{romano2019cqr,
  title={Conformalized quantile regression},
  author={Romano, Yaniv and Patterson, Evan and Candes, Emmanuel},
  journal={Advances in Neural Information Processing Systems (NeurIPS)},
  volume={32},
  year={2019}
}

@article{geifman2017selective,
  title={Selective classification for deep neural networks},
  author={Geifman, Yonatan and El-Yaniv, Ran},
  journal={Advances in Neural Information Processing Systems (NeurIPS)},
  volume={30},
  year={2017}
}

@article{hirschfeld2020uncertainty,
  title={Uncertainty quantification using neural networks for molecular property prediction},
  author={Hirschfeld, Lior and Swanson, Kyle and Yang, Kevin and Barzilay, Regina and Coley, Connor W},
  journal={Journal of Chemical Information and Modeling},
  volume={60},
  number={8},
  pages={3770--3780},
  year={2020}
}

@article{sheridan2012three,
  title={Three useful dimensions for domain applicability in {QSAR} models using random forest},
  author={Sheridan, Robert P},
  journal={Journal of Chemical Information and Modeling},
  volume={52},
  number={3},
  pages={814--823},
  year={2012}
}

@article{rogers2010extended,
  title={Extended-connectivity fingerprints},
  author={Rogers, David and Hahn, Mathew},
  journal={Journal of Chemical Information and Modeling},
  volume={50},
  number={5},
  pages={742--754},
  year={2010}
}

@article{stokes2020deep,
  title={A deep learning approach to antibiotic discovery},
  author={Stokes, Jonathan M and Yang, Kevin and Swanson, Kyle and Jin, Wengong and Cubillos-Ruiz, Andres and Donghia, Nina M and MacNair, Craig R and French, Shawn and Carfrae, Lindsey A and Bloom-Ackermann, Zohar and others},
  journal={Cell},
  volume={180},
  number={4},
  pages={688--702.e13},
  year={2020}
}

@article{li2023knowledge,
  title={A knowledge-guided pre-training framework for improving molecular representation learning},
  author={Li, Han and Zhang, Ruotian and Min, Yaosen and Ma, Dacheng and Zhao, Dan and Zeng, Jianyang},
  journal={Nature Communications},
  volume={14},
  number={1},
  pages={7568},
  year={2023}
}

@inproceedings{zhou2023unimol,
  title={{Uni-Mol}: A Universal {3D} Molecular Representation Learning Framework},
  author={Zhou, Gengmo and Gao, Zhifeng and Ding, Qiankun and Zheng, Hang and Xu, Hongteng and Wei, Zhewei and Zhang, Linfeng and Ke, Guolin},
  booktitle={International Conference on Learning Representations (ICLR)},
  year={2023}
}

@article{gneiting2007strictly,
  title={Strictly proper scoring rules, prediction, and estimation},
  author={Gneiting, Tilmann and Raftery, Adrian E},
  journal={Journal of the American Statistical Association},
  volume={102},
  number={477},
  pages={359--378},
  year={2007}
}

@article{efron1973stein,
  title={Stein's estimation rule and its competitors---an empirical {Bayes} approach},
  author={Efron, Bradley and Morris, Carl},
  journal={Journal of the American Statistical Association},
  volume={68},
  number={341},
  pages={117--130},
  year={1973}
}

@article{rousseeuw1993alternatives,
  title={Alternatives to the median absolute deviation},
  author={Rousseeuw, Peter J and Croux, Christophe},
  journal={Journal of the American Statistical Association},
  volume={88},
  number={424},
  pages={1273--1283},
  year={1993}
}

@inproceedings{lakshminarayanan2017simple,
  title={Simple and Scalable Predictive Uncertainty Estimation using Deep Ensembles},
  author={Lakshminarayanan, Balaji and Pritzel, Alexander and Blundell, Charles},
  booktitle={Advances in Neural Information Processing Systems (NeurIPS)},
  volume={30},
  year={2017}
}

@inproceedings{gal2016dropout,
  title={Dropout as a {Bayesian} Approximation: Representing Model Uncertainty in Deep Learning},
  author={Gal, Yarin and Ghahramani, Zoubin},
  booktitle={International Conference on Machine Learning (ICML)},
  volume={48},
  pages={1050--1059},
  year={2016}
}

@inproceedings{ovadia2019trust,
  title={Can You Trust Your Model's Uncertainty? {Evaluating} Predictive Uncertainty Under Dataset Shift},
  author={Ovadia, Yaniv and Fertig, Emily and Ren, Jie and Nado, Zachary and Sculley, D and Nowozin, Sebastian and Dillon, Joshua V and Lakshminarayanan, Balaji and Snoek, Jasper},
  booktitle={Advances in Neural Information Processing Systems (NeurIPS)},
  volume={32},
  year={2019}
}

@inproceedings{kendall2017uncertainties,
  title={What Uncertainties Do We Need in {Bayesian} Deep Learning for Computer Vision?},
  author={Kendall, Alex and Gal, Yarin},
  booktitle={Advances in Neural Information Processing Systems (NeurIPS)},
  volume={30},
  year={2017}
}

@article{fort2019deep,
  title={Deep Ensembles: A Loss Landscape Perspective},
  author={Fort, Stanislav and Hu, Huiyi and Lakshminarayanan, Balaji},
  journal={arXiv preprint arXiv:1912.02757},
  year={2019}
}

@article{houlsby2011bayesian,
  title={{Bayesian} Active Learning for Classification and Preference Learning},
  author={Houlsby, Neil and Husz{\'a}r, Ferenc and Ghahramani, Zoubin and Lengyel, M{\'a}t{\'e}},
  journal={arXiv preprint arXiv:1112.5745},
  year={2011}
}

@article{soleimany2021evidential,
  title={Evidential Deep Learning for Guided Molecular Property Prediction and Discovery},
  author={Soleimany, Ava P and Amini, Alexander and Goldman, Samuel and Rus, Daniela and Bhatia, Sangeeta N and Coley, Connor W},
  journal={ACS Central Science},
  volume={7},
  number={8},
  pages={1356--1367},
  year={2021}
}

@article{scalia2020evaluating,
  title={Evaluating Scalable Uncertainty Estimation Methods for Deep Learning-Based Molecular Property Prediction},
  author={Scalia, Gabriele and Grambow, Colin A and Pernici, Barbara and Li, Yi-Pei and Green, William H},
  journal={Journal of Chemical Information and Modeling},
  volume={60},
  number={6},
  pages={2697--2717},
  year={2020}
}

@article{janet2019quantitative,
  title={A quantitative uncertainty metric controls error in neural network-driven chemical discovery},
  author={Janet, Jon Paul and Duan, Chenru and Yang, Tzuhsiung and Nandy, Aditya and Kulik, Heather J},
  journal={Chemical Science},
  volume={10},
  number={34},
  pages={7913--7922},
  year={2019}
}

@inproceedings{ji2022drugood,
  title={{DrugOOD}: Out-of-Distribution Dataset Curator and Benchmark for {AI}-Aided Drug Discovery---A Focus on Affinity Prediction Problems with Noise Annotations},
  author={Ji, Yuanfeng and Zhang, Lu and Wu, Jiaxiang and Wu, Bingzhe and Li, Lanqing and Huang, Long-Kai and Xu, Tingyang and Rong, Yu and Ren, Jie and Xue, Ding and Lai, Houtim and Xu, Shaoyong and Feng, Jing and Liu, Wei and Luo, Ping and Zhou, Shuigeng and Huang, Junzhou and Zhao, Peilin and Bian, Yatao},
  booktitle={Proceedings of the AAAI Conference on Artificial Intelligence},
  volume={37},
  pages={8023--8031},
  year={2023}
}

@inproceedings{koh2021wilds,
  title={{WILDS}: A Benchmark of in-the-Wild Distribution Shifts},
  author={Koh, Pang Wei and Sagawa, Shiori and Marklund, Henrik and Xie, Sang Michael and Zhang, Marvin and Balsubramani, Akshay and Hu, Weihua and Yasunaga, Michihiro and Phillips, Richard Lanas and Gao, Irena and others},
  booktitle={International Conference on Machine Learning (ICML)},
  volume={139},
  pages={5637--5664},
  year={2021}
}

@article{deng2023systematic,
  title={A systematic study of key elements underlying molecular property prediction},
  author={Deng, Jianyuan and Yang, Zhibo and Wang, Hehe and Ojima, Iwao and Samaras, Dimitris and Wang, Fusheng},
  journal={Nature Communications},
  volume={14},
  pages={6395},
  year={2023}
}

@article{breiman1996stacked,
  title={Stacked Regressions},
  author={Breiman, Leo},
  journal={Machine Learning},
  volume={24},
  number={1},
  pages={49--64},
  year={1996}
}

@inproceedings{dietterich2000ensemble,
  title={Ensemble Methods in Machine Learning},
  author={Dietterich, Thomas G},
  booktitle={Multiple Classifier Systems (MCS)},
  volume={1857},
  pages={1--15},
  year={2000}
}

@article{norinder2014introducing,
  title={Introducing Conformal Prediction in Predictive Modeling: A Transparent and Flexible Alternative to Applicability Domain Determination},
  author={Norinder, Ulf and Carlsson, Lars and Boyer, Scott and Eklund, Martin},
  journal={Journal of Chemical Information and Modeling},
  volume={54},
  number={6},
  pages={1596--1603},
  year={2014}
}

@article{alvarsson2021predicting,
  title={Predicting with confidence: using conformal prediction in drug discovery},
  author={Alvarsson, Jonathan and Arvidsson McShane, Staffan and Norinder, Ulf and Spjuth, Ola},
  journal={Journal of Pharmaceutical Sciences},
  volume={110},
  number={1},
  pages={42--49},
  year={2021}
}

@article{barber2021predictive,
  title={Predictive inference with the jackknife+},
  author={Barber, Rina Foygel and Cand{\`e}s, Emmanuel J and Ramdas, Aaditya and Tibshirani, Ryan J},
  journal={The Annals of Statistics},
  volume={49},
  number={1},
  pages={486--507},
  year={2021}
}

@inproceedings{gibbs2021adaptive,
  title={Adaptive Conformal Inference Under Distribution Shift},
  author={Gibbs, Isaac and Cand{\`e}s, Emmanuel},
  booktitle={Advances in Neural Information Processing Systems (NeurIPS)},
  volume={34},
  year={2021}
}

@article{angelopoulos2023conformal,
  title={Conformal Prediction: A Gentle Introduction},
  author={Angelopoulos, Anastasios N and Bates, Stephen},
  journal={Foundations and Trends in Machine Learning},
  volume={16},
  number={4},
  pages={494--591},
  year={2023}
}

@book{vovk2005algorithmic,
  title={Algorithmic Learning in a Random World},
  author={Vovk, Vladimir and Gammerman, Alex and Shafer, Glenn},
  publisher={Springer},
  year={2005}
}

@article{dutschmann2023large,
  title={Large-scale evaluation of $k$-fold cross-validation ensembles for uncertainty estimation},
  author={Dutschmann, Tim-Marten and Kinzel, Lisa and ter Laak, Antonius and Baumann, Knut},
  journal={Journal of Cheminformatics},
  volume={15},
  number={1},
  pages={49},
  year={2023}
}

@article{svensson2025enhancing,
  title={Enhancing uncertainty quantification in drug discovery with censored regression labels},
  author={Svensson, Emma and Friesacher, Hannah Rosa and Winiwarter, Susanne and Mervin, Lewis and Arany, Adam and Engkvist, Ola},
  journal={Artificial Intelligence in the Life Sciences},
  volume={7},
  pages={100128},
  year={2025}
}

@article{zheng2026beyond,
  title={Beyond Scaffold Splits: Structural-Frontier Evaluation Reveals Hidden Failures in {ADMET} Models},
  author={Zheng, Jiacheng and Guo, Chang and Wang, Zixuan and Liu, Xinyu and Chen, Hao},
  journal={arXiv preprint arXiv:2607.10729},
  year={2026}
}
\bibliographystyle{icml2027}

\newpage
\appendix
\onecolumn

\section{Proofs of Propositions~\ref{prop:anova}, \ref{prop:align}, and~\ref{prop:fallback}}
\label{app:proofs}

\begin{proof}[Proof of Proposition~\ref{prop:anova}]
Let $M \in \{1,\dots,M\}$ have distribution $\boldsymbol{w}(x) \in \Delta^{M-1}$ and $K \in \{1,\dots,K\}$ be uniform independent of $M$, and set $F = \tilde{f}_M^{(K)}(x)$.
By the Law of Total Variance,
\[
  \begin{aligned}
    \operatorname{Var}(F)
    &= \operatorname{Var}_M\big(\mathbb{E}_K[F \mid M]\big) + \mathbb{E}_M\big[\operatorname{Var}_K(F \mid M)\big] \\
    &= \sum_{m=1}^M w_m(x)\big(\bar{f}_m(x) - \bar{f}(x)\big)^2 + \sum_{m=1}^M w_m(x)\operatorname{Var}_k\big(\tilde{f}_m^{(k)}(x)\big)
    = V_{\mathrm{dis}}(x) + V_{\mathrm{scaf}}(x).
  \end{aligned}
\]
Now write $d_m^{(k)}(x) = \tilde{f}_m^{(k)}(x) - \bar{f}_m(x)$ (which satisfies $\frac{1}{K}\sum_{k=1}^K d_m^{(k)}(x) = 0$) and $\bar{d}^{(k)}(x) = \sum_{m=1}^M w_m(x) d_m^{(k)}(x)$ (which likewise has zero mean over $k$). For each fixed fold $k$, the cross-term vanishes identically because $\sum_{m=1}^M w_m(x) = 1$:
\[
  \sum_{m=1}^M w_m(x)\big(d_m^{(k)}(x) - \bar{d}^{(k)}(x)\big)\bar{d}^{(k)}(x)
  = \bar{d}^{(k)}(x)\!\left(\sum_{m=1}^M w_m(x) d_m^{(k)}(x) - \bar{d}^{(k)}(x)\right) = 0,
\]
and therefore $\sum_{m=1}^M w_m(x) (d_m^{(k)}(x))^2 = (\bar{d}^{(k)}(x))^2 + \sum_{m=1}^M w_m(x)(d_m^{(k)}(x) - \bar{d}^{(k)}(x))^2$. Averaging over $k \in \{1,\dots,K\}$ gives
\[
  V_{\mathrm{scaf}}(x)
  = \frac{1}{K}\sum_{k=1}^K (\bar{d}^{(k)}(x))^2 + \frac{1}{K}\sum_{k=1}^K \sum_{m=1}^M w_m(x)\big(d_m^{(k)}(x) - \bar{d}^{(k)}(x)\big)^2
  = V_{\mathrm{mix\text{-}stack}}(x) + V_{\mathrm{cancel}}(x),
\]
since $\sum_m w_m(x)\tilde{f}_m^{(k)}(x) - \bar{f}(x) = \bar{d}^{(k)}(x)$. Because $w_m(x) \ge 0$, all three terms $V_{\mathrm{dis}}, V_{\mathrm{mix\text{-}stack}}, V_{\mathrm{cancel}}$ are non-negative and $V_{\mathrm{scaf}}(x) \ge V_{\mathrm{mix\text{-}stack}}(x)$ identically.
\emph{(i)} If $\bar{f}_m(x) = y + \delta(x)$ for all active $m \in \mathcal{A}$, then $\bar{f}(x) = y + \delta(x)$ and $V_{\mathrm{dis}}(x) = 0$ regardless of $|\delta(x)|$, leaving $V_{\mathrm{tot}}(x) = V_{\mathrm{scaf}}(x)$.
\emph{(ii)} If $\bar{d}^{(k)}(x) = 0$ for every fold $k$ while $d_m^{(k)}(x) \neq 0$ for some active $m, k$, then $V_{\mathrm{mix\text{-}stack}}(x) = 0$ identically while $V_{\mathrm{scaf}}(x) = V_{\mathrm{cancel}}(x) > 0$.
\end{proof}

\begin{proof}[Proof of Proposition~\ref{prop:align}]
\textbf{Part 1 (Calibrated Log-Odds Evidence Scale).}
Let $Y \in \{0, 1\}$ have prior odds $\pi_1 / \pi_0$ and let $f_1(x), \dots, f_M(x)$ be conditionally independent given $Y$ with non-degenerate log-likelihood ratios $\ell_m(x) = \log \frac{P(f_m(x)\mid Y=1)}{P(f_m(x)\mid Y=0)}$ satisfying $\operatorname{Var}(\ell_m(X) \mid Y) > 0$.
Since $z_m(x) = \log(\pi_1/\pi_0) + \ell_m(x)$, Bayes rule yields
\[
  \operatorname{logit} P(Y=1 \mid f_1(x), \dots, f_M(x))
  = \log \frac{\pi_1}{\pi_0} + \sum_{m=1}^M \ell_m(x)
  = (1 - M)\log \frac{\pi_1}{\pi_0} + \sum_{m=1}^M z_m(x) = b_0 + \sum_{m=1}^M z_m(x).
\]
Consider any unit-simplex combination $b + \sum_{m=1}^M w_m z_m(x)$ with $w_m \ge 0$ and $\sum_m w_m = 1$. Subtracting from the Bayes log-odds yields the discrepancy $c + \sum_{m=1}^M (1 - w_m)\ell_m(x)$ for a constant $c$. Because $M \ge 2$ and $\sum_m w_m = 1$, at least one index satisfies $1 - w_m > 0$; by conditional independence and $\operatorname{Var}(\ell_m(X) \mid Y) > 0$, this discrepancy has strictly positive variance and hence is nonzero with positive probability. Because binary cross-entropy is a strictly proper scoring rule~\citep{gneiting2007strictly}, the true conditional posterior uniquely minimizes expected log-loss, so every unit-simplex combination incurs strictly higher expected binary cross-entropy.

\textbf{Part 2 (Convex-Simplex Extrapolation Bound).}
For any real target $y$ with expert errors $r_m(x) = f_m(x) - y$ obeying $|r_m(x)| \le B(x)$, any convex combination ($b_0 = 0$, $\beta_m \ge 0$, $\sum_m \beta_m = 1$) satisfies $|\sum_m \beta_m f_m(x) - y| = |\sum_m \beta_m r_m(x)| \le \sum_m \beta_m |r_m(x)| \le B(x)$.
Conversely, if $\sum_m \beta_m = 1$ with at least one negative entry, then $\Lambda(\boldsymbol{\beta}) = \sum_m |\beta_m| > 1$, and choosing $r_m(x) = \operatorname{sign}(\beta_m) B(x)$ yields $|\sum_m \beta_m f_m(x) - y| = \Lambda(\boldsymbol{\beta}) B(x) > B(x)$.
(On MAE tasks where finite $\lambda_{\mathrm{aff}}$ permits small departures from $b_0=0, S=1$, $\Psi(b, \boldsymbol{\beta})$ trades off debiasing against this simplex bound.)
\end{proof}

\begin{proof}[Proof of Proposition~\ref{prop:fallback}]
\textbf{Part 1 (Conditional Complexity).}
Fix the active-set prior $\boldsymbol{w}_0$ ($w_{0,m} = 0$ for $m \notin \mathcal{A}$), active slope $S_{\mathcal{A}}$, bounded aligned scores $|z_m(x)| \le B$, and bounded local risk features $|\hat{r}_m^{\mathrm{loc}}(x)| \le R$.
For $\tau \in [0, \tau_{\max}]$, $\frac{\partial w_m}{\partial \tau} = -w_m(\hat{r}_m^{\mathrm{loc}} - \sum_{j \in \mathcal{A}} w_j \hat{r}_j^{\mathrm{loc}})$ implies $\sum_{m \in \mathcal{A}} |\frac{\partial w_m}{\partial \tau}| \le 2R$.
Hence the combined aligned score $g(x; \tau) = b_0 + S_{\mathcal{A}} \sum_{m \in \mathcal{A}} w_m(x; \tau) z_m(x)$ satisfies $|\frac{\partial g}{\partial \tau}| \le 2 S_{\mathcal{A}} B R$.
Under an $L$-Lipschitz loss in $g$, the $1$-parameter loss class over $\tau \in [0, \tau_{\max}]$ has $\epsilon$-covering number at most $\lceil c L S_{\mathcal{A}} B R \tau_{\max} / \epsilon \rceil$; Dudley's entropy integral yields empirical Rademacher complexity $\mathcal{O}(L S_{\mathcal{A}} B R \tau_{\max}/\sqrt{N})$, independent of molecular representation dimension $d$.

\textbf{Part 2 (Algebraic Fallback Bound).}
Let $u_m(x) = -\tau_{\mathrm{loc}} \hat{r}_m^{\mathrm{loc}}(x)$ for $m \in \mathcal{A}$ with $u_{\max} = \max_{m \in \mathcal{A}} |u_m(x)|$.
Because $w_{0,m} = 0$ outside $\mathcal{A}$ and $\sum_{m \in \mathcal{A}} w_{0,m} = 1$, the path $t \in [0, 1] \mapsto \boldsymbol{w}_t(x) \propto \boldsymbol{w}_0 \odot \exp(t \boldsymbol{u}(x))$ satisfies $\boldsymbol{w}_0(x) = \boldsymbol{w}_0$ identically at $t=0$ (and at $\tau_{\mathrm{loc}} = 0$). Integrating its derivative yields
\[
  \begin{aligned}
    \|\boldsymbol{w}(x) - \boldsymbol{w}_0\|_1
    &= \Big\|\int_0^1 \frac{d \boldsymbol{w}_t(x)}{dt}\, dt\Big\|_1
    \le \int_0^1 \sum_{m \in \mathcal{A}} w_{t,m}(x)\big|u_m(x) - \mathbb{E}_{\boldsymbol{w}_t}[u(x)]\big|\, dt \\
    &\le 2 u_{\max}
    = 2 \tau_{\mathrm{loc}} \frac{N_{\mathrm{eff}}(x)}{N_{\mathrm{eff}}(x) + \kappa} \max_{m \in \mathcal{A}} |\tilde{r}_m(x)|.
  \end{aligned}
\]
By H\"older's inequality, $|\hat{y}^{\mathrm{al}}(x) - \hat{y}_0^{\mathrm{al}}(x)| = S_{\mathcal{A}} |(\boldsymbol{w}(x) - \boldsymbol{w}_0)^\top \boldsymbol{z}(x)| \le S_{\mathcal{A}} B \|\boldsymbol{w}(x) - \boldsymbol{w}_0\|_1$, and $\lim_{N_{\mathrm{eff}}(x)\to 0} \boldsymbol{w}(x) = \boldsymbol{w}_0$.
\end{proof}

\section{Training, Hyperparameter Grids, $U_{\mathrm{dual}}$, and Data-Flow Details}
\label{app:alg}

Algorithms~\ref{alg:train} and~\ref{alg:infer} summarize \method{} training and single-query inference.
\textbf{Hyperparameter Grids and Inner-CV Protocol:}
Global regularization $\lambda$ is selected via inner 5-fold Bemis--Murcko scaffold CV over $\{0.05, 0.25, 1.0, 4.0, 16.0, 64.0\}$ (and $\lambda_{\mathrm{aff}} \in \{0.0, 0.05, 0.25, 1.0\}$ on MAE with smooth Huber loss $\delta{=}0.5\sigma_y$); $\tau_{\mathrm{loc}}$ is tuned over $\{0.0, 0.05, 0.1, 0.2, 0.4, 0.8, 1.5\}$ using out-of-fold kernel exclusions ($j \notin F_{k(i)}$) so no query's own fold contributes to its local kernel estimate $\bar{e}_m^{\mathrm{loc}}(x_i)$.
Stage-1 aligners $\mathcal{T}_m$ and global error moments $(\bar{e}_m, s_{e,m})$ are fit once on the full OOF matrix $\mathcal{D}_{\mathrm{tv}}$ during standard training (introducing minor inner-CV optimism without touching $\mathcal{D}_{\mathrm{te}}$), while in the arbitrator-nested cross-conformal loop (Appendix~\ref{app:conformal}) every aligner, distance normalizer, local moment, stacker, and shift weight is refitted strictly on $\mathcal{D}_{\mathrm{tv}} \setminus F_k$.
\textbf{Construction of $U_{\mathrm{dual}}(x)$:}
On OOF residuals $e_i$, non-negative ridge weights $\boldsymbol{v} \ge \boldsymbol{0}$ ($\sum v_j = 1$) project standardized five-manifold AD distances onto a scalar shift score $u_{\mathrm{shift}}(x)$; standardizing $U_{\mathrm{dis}}$ and $u_{\mathrm{shift}}$ using OOF means/stds into $(z_{\mathrm{dis}}, z_{\mathrm{sh}})$, we set $U_{\mathrm{dual}}(x) = \frac{1}{\gamma}\log\!\big(\eta \exp(\gamma \tilde{z}_{\mathrm{dis}}) + (1{-}\eta)\exp(\gamma \tilde{z}_{\mathrm{sh}})\big)$ with $\gamma{=}1.2$, clipping $\tilde{z} \in [-5,6]$, and choosing $\eta \in \{0.25,0.35,0.50,0.65,0.75\}$ by OOF error correlation.
\textbf{Evaluation Protocols:}
(1) Point prediction and UQ fit exclusively on $\mathcal{D}_{\mathrm{tv}}$ and query $\mathcal{D}_{\mathrm{te}}$ once.
(2) Fixed-score independent-scaffold split conformal (Table~\ref{tab:conformal}) holds out $\sim 20\%$ stratified disjoint scaffold keys across 3 draws before base-model training using the five non-D-MPNN paradigms (MiniMol, ChemBERTa, GIN-SSL, MapLight, MapLight-GNN; 4 inner folds, omitting Chemprop due to $12\times$ base-model retraining across 3 draws $\times$ 4 folds), fitting all models and $\sigma_0$ solely on $\mathcal{D}_{\mathrm{prop}}$.
(3) Arbitrator-nested cross-conformal (Table~\ref{tab:conformal_nested}, Appendix~\ref{app:conformal}) refits all arbitration/scaling parameters on $\mathcal{D}_{\mathrm{tv}} \setminus F_k$ over precomputed 5-fold OOF predictions.

\begin{algorithm}[ht]
\caption{\method{} Training (5-Fold Bemis--Murcko Scaffold CV)}
\label{alg:train}
\begin{algorithmic}[1]
\STATE {\bfseries Input:} Training-validation set $\mathcal{D}_{\mathrm{tv}} = \{(x_i, y_i)\}_{i=1}^N$, $M{=}6$ paradigms, metric $\mathcal{M}$, shrinkage $\kappa{=}10$
\STATE Partition $\mathcal{D}_{\mathrm{tv}}$ into $K{=}5$ disjoint inner Bemis--Murcko scaffold folds $\{F_1,\dots,F_K\}$.
\FOR{$k=1$ {\bfseries to} $K$ {\bfseries and} $m=1$ {\bfseries to} $M$}
  \STATE Fit $f_m^{(k)}$ on $\mathcal{D}_{\mathrm{tv}} \setminus F_k$; compute OOF predictions $\hat{y}_{i,m}^{\mathrm{oof}} \leftarrow f_m^{(k)}(x_i)$ for $i \in F_k$.
\ENDFOR
\STATE Fit Stage-1 aligners $\mathcal{T}_m$ and target transform on OOF; form $\boldsymbol{Z}_{\mathrm{oof}}$ and per-expert losses $\boldsymbol{E}_{\mathrm{oof}}$.
\STATE Compute out-of-scaffold kernel $K(x_i, x_j)$, $N_{\mathrm{eff}}(x_i)$, and $\hat{r}_m^{\mathrm{loc}}(x_i)$ via Equations~(\ref{eq:kernel})--(\ref{eq:eb_risk}).
\STATE Select $(\lambda, \lambda_{\mathrm{aff}})$ for $(b_0, \boldsymbol{\beta}^{\mathrm{glob}})$ and optional local-probe scalar $\tau_{\mathrm{loc}} \ge 0$ via inner $K$-fold scaffold CV on OOF.
\STATE Refit $(b_0, \boldsymbol{\beta}^{\mathrm{glob}})$ on full $\boldsymbol{Z}_{\mathrm{oof}}$ and freeze OOF shift/disagreement scalers and $\sigma_0$.
\STATE {\bfseries Return:} $\{\mathcal{T}_m\}$, $(b_0, \boldsymbol{\beta}^{\mathrm{glob}})$, $\tau_{\mathrm{loc}}$, frozen OOF scalers, and conformal parameters.
\end{algorithmic}
\end{algorithm}

\begin{algorithm}[ht]
\caption{\method{} Single-Query Inference, Law of Total Variance, and Conformal Intervals}
\label{alg:infer}
\begin{algorithmic}[1]
\STATE {\bfseries Input:} Single query molecule $x$, fold models $\{f_m^{(k)}\}_{k=1}^K$, fitted \method{} parameters
\STATE Map fold predictions into common calibrated space $\tilde{f}_m^{(k)}(x)$; form bagged means $\hat{y}_m(x)$ and aligned $z_m(x)$.
\STATE Evaluate $\hat{r}_m^{\mathrm{loc}}(x)$ against training reference $\mathcal{D}_{\mathrm{tv}}$; compute weights $\boldsymbol{w}(x)$ and $\hat{y}(x)$ via Equation~(\ref{eq:scada_pred}).
\STATE Compute exact ANOVA decomposition $V_{\mathrm{dis}}(x)$, $V_{\mathrm{scaf}}(x)$, and $U_{\mathrm{tot}}(x) = \sqrt{V_{\mathrm{dis}}(x) + V_{\mathrm{scaf}}(x)}$ via Equation~(\ref{eq:anova}).
\STATE For MAE endpoints, compute frozen conformal scale $\sigma(x)$ and interval $\hat{y}(x) \pm q_\alpha \sigma(x)$.
\STATE {\bfseries Return:} $\hat{y}(x)$, $\boldsymbol{w}(x)$, $(U_{\mathrm{dis}}(x), U_{\mathrm{scaf}}(x), U_{\mathrm{tot}}(x))$, and $\hat{C}_\alpha(x)$.
\end{algorithmic}
\end{algorithm}

\FloatBarrier
\section{Complete 22-Endpoint TDC-ADMET and MoleculeNet Prediction Tables}
\label{app:full_tdc}

Table~\ref{tab:tdc_full} reports per-endpoint scores across all 22 TDC-ADMET tasks for eight displayed methods alongside the constituent 5-fold spread of \method{}; Table~\ref{tab:single_experts} details all six individual heterogeneous base experts; Table~\ref{tab:molnet} summarizes cross-benchmark prediction across the five MoleculeNet datasets.

\begin{table}[ht]
\caption{Complete per-endpoint TDC-ADMET benchmark across all 22 tasks (8 displayed methods; GNN-MoCE* and DES-KNN* denote frozen-expert adaptations; average midrank at bottom is computed within these 8 displayed methods, whereas main-text Figure~\ref{fig:benchmark} and Table~\ref{tab:wilcoxon} report midranks over all 13 methods). All ties at displayed precision are identically \textbf{bolded} (best) or \underline{underlined} (second-best). Rightmost column reports constituent 5-fold spread of \textsc{SCADA}.}
\label{tab:tdc_full}
\vskip 0.08in
\begin{center}
\resizebox{\textwidth}{!}{\begin{scriptsize}
\setlength{\tabcolsep}{3.6pt}
\begin{tabular}{llcccccccc|c}
\toprule
\textbf{Task} & \textbf{Metric} & \textbf{Best Single} & \textbf{Mean} & \textbf{Caruana} & \textbf{Lin. Stack} & \textbf{GBDT (+FP)} & \textbf{GNN-MoCE*} & \textbf{DES-KNN*} & \textbf{SCADA} & \textbf{SCADA (5-fold)} \\
\midrule
\multicolumn{11}{c}{\textit{Absorption}} \\
\midrule
Caco-2 & MAE $\downarrow$ & \underline{0.269} & \underline{0.269} & \underline{0.269} & 0.277 & 0.278 & \textbf{0.268} & 0.315 & \underline{0.269} & 0.288$\pm$0.014 \\
Bioav. & AUROC $\uparrow$ & 0.718 & 0.736 & \textbf{0.744} & 0.735 & 0.699 & 0.739 & 0.706 & \underline{0.741} & 0.725$\pm$0.035 \\
Lipo. & MAE $\downarrow$ & 0.449 & 0.484 & 0.426 & 0.423 & \underline{0.419} & 0.428 & 0.470 & \textbf{0.418} & 0.434$\pm$0.007 \\
Solubility & MAE $\downarrow$ & 0.721 & 0.719 & \underline{0.694} & 0.695 & 0.697 & 0.695 & 0.754 & \textbf{0.693} & 0.707$\pm$0.012 \\
HIA & AUROC $\uparrow$ & 0.989 & 0.991 & \underline{0.994} & \textbf{0.995} & 0.993 & 0.992 & \textbf{0.995} & \underline{0.994} & 0.992$\pm$0.002 \\
Pgp & AUROC $\uparrow$ & 0.932 & 0.944 & \textbf{0.946} & \underline{0.945} & 0.943 & 0.944 & 0.921 & 0.944 & 0.942$\pm$0.004 \\
\midrule
\multicolumn{11}{c}{\textit{Distribution}} \\
\midrule
BBB & AUROC $\uparrow$ & 0.922 & 0.930 & 0.929 & \underline{0.932} & 0.926 & 0.928 & 0.894 & \textbf{0.933} & 0.926$\pm$0.002 \\
PPBR & MAE $\downarrow$ & 7.62 & 7.21 & 7.08 & 7.08 & \textbf{6.88} & 7.07 & 7.87 & \underline{7.01} & 7.24$\pm$0.21 \\
VDss & Spear. $\uparrow$ & 0.717 & 0.710 & \textbf{0.730} & 0.680 & 0.714 & \underline{0.724} & 0.704 & 0.716 & 0.709$\pm$0.005 \\
\midrule
\multicolumn{11}{c}{\textit{Metabolism}} \\
\midrule
CYP2C9-I & AUPRC $\uparrow$ & 0.858 & 0.849 & 0.876 & \textbf{0.883} & \textbf{0.883} & 0.875 & 0.839 & \underline{0.881} & 0.876$\pm$0.003 \\
CYP2D6-I & AUPRC $\uparrow$ & 0.787 & 0.772 & 0.804 & \textbf{0.808} & 0.802 & 0.804 & 0.714 & \underline{0.806} & 0.800$\pm$0.005 \\
CYP3A4-I & AUPRC $\uparrow$ & 0.916 & 0.911 & \underline{0.923} & \textbf{0.924} & 0.922 & \underline{0.923} & 0.878 & \textbf{0.924} & 0.921$\pm$0.002 \\
CYP2C9-S & AUPRC $\uparrow$ & 0.422 & 0.420 & 0.441 & \textbf{0.458} & 0.417 & 0.429 & 0.402 & \underline{0.444} & 0.451$\pm$0.018 \\
CYP2D6-S & AUPRC $\uparrow$ & 0.715 & 0.714 & \textbf{0.720} & 0.716 & 0.716 & 0.716 & 0.683 & \underline{0.717} & 0.712$\pm$0.022 \\
CYP3A4-S & AUROC $\uparrow$ & 0.654 & \underline{0.681} & 0.656 & 0.656 & \underline{0.681} & 0.657 & \textbf{0.698} & 0.663 & 0.662$\pm$0.013 \\
\midrule
\multicolumn{11}{c}{\textit{Excretion}} \\
\midrule
Half-Life & Spear. $\uparrow$ & 0.620 & 0.622 & 0.629 & \textbf{0.678} & 0.588 & 0.633 & 0.526 & \underline{0.644} & 0.623$\pm$0.017 \\
CL-Hepa & Spear. $\uparrow$ & 0.494 & 0.512 & 0.530 & \underline{0.531} & 0.527 & 0.526 & 0.488 & \textbf{0.543} & 0.526$\pm$0.014 \\
CL-Micro & Spear. $\uparrow$ & 0.619 & 0.631 & 0.645 & \underline{0.646} & 0.629 & 0.640 & 0.628 & \textbf{0.649} & 0.637$\pm$0.010 \\
\midrule
\multicolumn{11}{c}{\textit{Toxicity}} \\
\midrule
LD50 & MAE $\downarrow$ & 0.585 & 0.586 & \underline{0.574} & \underline{0.574} & 0.589 & \underline{0.574} & 0.616 & \textbf{0.573} & 0.580$\pm$0.009 \\
hERG & AUROC $\uparrow$ & \textbf{0.883} & 0.861 & \underline{0.872} & 0.869 & 0.825 & 0.867 & 0.826 & 0.871 & 0.863$\pm$0.021 \\
Ames & AUROC $\uparrow$ & 0.868 & 0.878 & 0.880 & \underline{0.881} & \textbf{0.883} & 0.880 & 0.858 & \underline{0.881} & 0.876$\pm$0.003 \\
DILI & AUROC $\uparrow$ & 0.920 & \underline{0.925} & 0.919 & 0.919 & 0.904 & \textbf{0.929} & 0.922 & 0.919 & 0.915$\pm$0.013 \\
\midrule
\textbf{Midrank (8-method)} $\downarrow$ & -- & 5.95 & 5.55 & 3.36 & 3.25 & 4.95 & 3.73 & 6.91 & \textbf{2.30} & -- \\
\bottomrule
\end{tabular}
\end{scriptsize}}
\end{center}
\end{table}

\begin{table}[ht]
\caption{Held-out test performance of all six individual heterogeneous base experts compared against \textsc{SCADA} across the 22 TDC-ADMET endpoints. All ties at displayed precision are identically bolded.}
\label{tab:single_experts}
\vskip 0.08in
\begin{center}
\begin{scriptsize}
\setlength{\tabcolsep}{4.0pt}
\begin{tabular}{llcccccc|c}
\toprule
\textbf{Task} & \textbf{Metric} & \textbf{MapLight} & \textbf{MapLight-GNN} & \textbf{MiniMol} & \textbf{ChemBERTa} & \textbf{GIN-SSL} & \textbf{Chemprop} & \textbf{SCADA} \\
\midrule
Caco-2 & MAE $\downarrow$ & \textbf{0.269} & 0.279 & 0.285 & 0.366 & 0.425 & 0.315 & \textbf{0.269} \\
Bioav. & AUROC $\uparrow$ & 0.741 & \textbf{0.746} & 0.718 & 0.645 & 0.706 & 0.693 & 0.741 \\
Lipo. & MAE $\downarrow$ & 0.553 & 0.530 & 0.449 & 0.703 & 0.506 & 0.568 & \textbf{0.418} \\
Solubility & MAE $\downarrow$ & 0.799 & 0.797 & 0.721 & 0.958 & 1.007 & 0.760 & \textbf{0.693} \\
HIA & AUROC $\uparrow$ & 0.980 & 0.989 & \textbf{0.998} & 0.935 & 0.975 & 0.968 & 0.994 \\
Pgp & AUROC $\uparrow$ & 0.929 & 0.932 & 0.926 & 0.892 & 0.924 & 0.895 & \textbf{0.944} \\
BBB & AUROC $\uparrow$ & 0.922 & 0.917 & 0.915 & 0.858 & 0.899 & 0.915 & \textbf{0.933} \\
PPBR & MAE $\downarrow$ & 7.68 & 7.59 & 7.62 & 9.26 & 7.67 & 7.61 & \textbf{7.01} \\
VDss & Spear. $\uparrow$ & 0.717 & \textbf{0.721} & 0.705 & 0.614 & 0.635 & 0.639 & 0.716 \\
CYP2C9-I & AUPRC $\uparrow$ & 0.785 & 0.858 & 0.817 & 0.713 & 0.874 & 0.765 & \textbf{0.881} \\
CYP2D6-I & AUPRC $\uparrow$ & 0.722 & 0.787 & 0.705 & 0.557 & 0.771 & 0.684 & \textbf{0.806} \\
CYP3A4-I & AUPRC $\uparrow$ & 0.879 & 0.916 & 0.866 & 0.814 & 0.910 & 0.866 & \textbf{0.924} \\
CYP2C9-S & AUPRC $\uparrow$ & 0.420 & \textbf{0.447} & 0.423 & 0.372 & 0.422 & \textbf{0.447} & 0.444 \\
CYP2D6-S & AUPRC $\uparrow$ & 0.711 & 0.715 & 0.670 & 0.613 & \textbf{0.739} & 0.679 & 0.717 \\
CYP3A4-S & AUROC $\uparrow$ & 0.654 & 0.644 & 0.673 & \textbf{0.683} & 0.635 & 0.607 & 0.663 \\
Half-Life & Spear. $\uparrow$ & 0.588 & 0.620 & \textbf{0.700} & 0.455 & 0.585 & 0.460 & 0.644 \\
CL-Hepa & Spear. $\uparrow$ & 0.464 & 0.494 & 0.478 & 0.372 & 0.525 & 0.468 & \textbf{0.543} \\
CL-Micro & Spear. $\uparrow$ & 0.621 & 0.648 & 0.619 & 0.455 & 0.605 & 0.606 & \textbf{0.649} \\
LD50 & MAE $\downarrow$ & 0.626 & 0.635 & 0.585 & 0.658 & 0.600 & 0.636 & \textbf{0.573} \\
hERG & AUROC $\uparrow$ & 0.877 & \textbf{0.883} & 0.812 & 0.814 & 0.776 & 0.839 & 0.871 \\
Ames & AUROC $\uparrow$ & 0.866 & 0.868 & 0.862 & 0.799 & 0.834 & 0.858 & \textbf{0.881} \\
DILI & AUROC $\uparrow$ & 0.889 & 0.920 & \textbf{0.957} & 0.817 & 0.817 & 0.906 & 0.919 \\
\bottomrule
\end{tabular}
\end{scriptsize}
\end{center}
\end{table}

\begin{table}[ht]
\caption{MoleculeNet prediction (AUROC \% $\uparrow$; 43 assays across 51 Bemis--Murcko splits, five frozen paradigms; MoCE* denotes frozen-expert adaptation). BBBP$^\dagger$ coincides with TDC BBB-Martins (1{,}975/1{,}975 structures); on the 4 non-TDC datasets, \textsc{SCADA} averages 84.03\% vs.\ 83.83\% Linear Stack.}
\label{tab:molnet}
\vskip 0.08in
\begin{center}
\begin{scriptsize}
\setlength{\tabcolsep}{2.9pt}
\begin{tabular}{lccccccc}
\toprule
\textbf{Dataset} & \textbf{Best} & \textbf{Mean} & \textbf{Caruana} & \textbf{Lin.} & \textbf{GBDT} & \textbf{MoCE*} & \textbf{SCADA} \\
\midrule
BBBP$^\dagger$ & 93.43 & 92.78 & 93.18 & 94.27 & \textbf{94.51} & 93.24 & 94.35 \\
BACE & 87.65 & \textbf{88.91} & 88.90 & 88.86 & 88.18 & 88.86 & 88.87 \\
ClinTox & 98.37 & 96.79 & 98.36 & \textbf{98.86} & 98.24 & 98.18 & 98.82 \\
SIDER & 66.14 & 65.08 & 65.79 & 66.56 & 66.28 & 66.24 & \textbf{66.61} \\
Tox21 & 80.10 & 79.72 & 81.63 & 81.04 & \textbf{81.91} & 81.57 & 81.82 \\
\midrule
\textbf{Mean (5)} & 85.14 & 84.66 & 85.57 & 85.92 & 85.82 & 85.62 & \textbf{86.10} \\
\bottomrule
\end{tabular}
\end{scriptsize}
\end{center}
\end{table}

\FloatBarrier
\section{Perturbation Controls, Expanded UQ Baselines, and Mechanism Diagnostics}
\label{app:perturbation}

Table~\ref{tab:perturbation} presents the matched $K{=}5$ perturbation-isolation study across all 22 TDC-ADMET endpoints and MiniMol fold-count sensitivity ($K{\in}\{3,5,10\}$).
Table~\ref{tab:uq_extra} details the expanded UQ baseline suite stratified by task family alongside the 4-way arbitration--UQ coupling ablation.
Table~\ref{tab:mechanism_diag} reports the three targeted mechanism diagnostics: (A) raw-probability vs.\ equally tuned raw-logit vs.\ Platt log-odds stacking across all 13 binary tasks; (B) transform-then-average vs.\ average-then-transform and mixture-center error consistency across all 22 tasks; and (C) multi-threshold disagreement sweep ($q{\in}\{25\%,33\%,50\%,67\%,100\%\}$) with 2{,}000-resample paired bootstrap $95\%$ CIs.
Table~\ref{tab:controls_extra} reports novelty-tercile UQ performance, kernel bandwidth sensitivity, and classification alignment variants.
Table~\ref{tab:nested_oof_comp} reports the nested-OOF residual fusion comparison across all 22 TDC endpoints (Panel~A) and the TDC-13 binary 0--1 misclassification and MacKay probit-marginalization comparison (Panel~B).

\begin{table}[ht]
\caption{Perturbation-isolation study across all 22 TDC-ADMET endpoints ($K{=}5$ members per paradigm, identical base architectures; $80\%$ subsets for scaffold/random folds vs.\ $100\%$ data for 5-seed Deep Ensembles, $5\times$ resampled Bootstrap, and $T{=}20$ stochastic passes for MC Dropout on the 3 neural paradigms). Fold and bootstrap protocols hold the optimization seed fixed. All signals rank identical \textsc{SCADA} errors (AUC$_{\mathrm{low}}$ averaged over 21 evaluable endpoints); bottom block sweeps $K \in \{3,5,10\}$ on MiniMol.}
\label{tab:perturbation}
\vskip 0.08in
\begin{center}
\begin{scriptsize}
\setlength{\tabcolsep}{4.0pt}
\begin{tabular}{lccccccc}
\toprule
\textbf{Protocol / Scope} & \textbf{AURC$\downarrow$} & \textbf{Red80$\uparrow$} & \textbf{$\rho$$\uparrow$} & \textbf{Sev.@30$\uparrow$} & \textbf{$\rho_{\mathrm{low}}$$\uparrow$} & \textbf{AUC$_{\mathrm{low}}$$\uparrow$} & \textbf{Nov.\ AURC$\downarrow$} \\
\midrule
\multicolumn{8}{c}{\textit{4-Paradigm Weighted (MiniMol, ChemBERTa, GIN-SSL, MapLight; $K{=}5$)}} \\
\midrule
\textbf{Scaffold 5-Fold (fixed seed)} & 0.838 & +12.9\% & +0.517 & 54.8\% & \textbf{+0.484} & \textbf{0.701} & 0.858 \\
Random 5-Fold (fixed seed) & 0.840 & +12.6\% & \textbf{+0.524} & 54.8\% & +0.474 & 0.679 & 0.860 \\
Bootstrap $5\times$ (fixed seed) & \textbf{0.833} & \textbf{+13.5\%} & +0.521 & \textbf{57.5\%} & +0.445 & 0.647 & \textbf{0.857} \\
Deep Ensemble (5-seed, 100\% data) & 0.843 & +13.2\% & +0.503 & 54.0\% & +0.461 & 0.648 & 0.858 \\
Cross-Paradigm Dis. (5-seed) & 0.862 & +11.5\% & +0.356 & 52.8\% & +0.178 & 0.595 & 0.881 \\
Cross-Paradigm Dis. (5-fold) & 0.876 & +10.7\% & +0.334 & 49.3\% & +0.161 & 0.540 & 0.892 \\
\midrule
\multicolumn{8}{c}{\textit{3-Neural Paradigms (MiniMol, ChemBERTa, GIN-SSL; includes MC Dropout $T{=}20$)}} \\
\midrule
\textbf{Scaffold 5-Fold (fixed seed)} & 0.850 & +11.9\% & +0.487 & 52.8\% & +0.441 & \textbf{0.682} & \textbf{0.855} \\
Random 5-Fold (fixed seed) & 0.850 & +12.1\% & \textbf{+0.492} & 51.7\% & +0.442 & 0.679 & 0.865 \\
Bootstrap $5\times$ (fixed seed) & \textbf{0.849} & +12.6\% & +0.482 & \textbf{53.4\%} & +0.413 & 0.651 & 0.871 \\
Deep Ensemble (5-seed) & 0.851 & +12.8\% & +0.488 & 53.3\% & +0.450 & 0.668 & 0.866 \\
MC Dropout ($T{=}20$) & \textbf{0.849} & \textbf{+13.0\%} & +0.481 & 52.7\% & \textbf{+0.455} & 0.680 & 0.871 \\
\midrule
\multicolumn{8}{c}{\textit{Fold-Count Sensitivity (MiniMol Scaffold $K$-Fold, fixed seed)}} \\
\midrule
MiniMol Scaffold $K{=}3$ & 0.878 & +10.5\% & +0.373 & 48.8\% & +0.289 & 0.631 & 0.907 \\
\textbf{MiniMol Scaffold $K{=}5$ (Default)} & 0.865 & +10.8\% & +0.439 & \textbf{51.8\%} & +0.401 & 0.682 & 0.882 \\
MiniMol Scaffold $K{=}10$ & \textbf{0.857} & \textbf{+12.3\%} & \textbf{+0.456} & 51.6\% & \textbf{+0.405} & \textbf{0.685} & \textbf{0.873} \\
\bottomrule
\end{tabular}
\end{scriptsize}
\end{center}
\end{table}

\begin{table}[ht]
\caption{Expanded uncertainty baselines across all 22 TDC-ADMET endpoints, stratified by task family (13 classification vs.\ 9 regression), alongside the 4-way arbitration--UQ coupling ablation. On classification tasks, predictive entropy $H(\hat{p})$ and supervised CatBoost error predictors (trained on per-expert aligned predictions, cross-expert disagreement, and AD distances) achieve lower global Rel-AURC via Bernoulli aleatoric scaling, whereas zero-parameter $U_{\mathrm{scaf}}$ achieves the highest low-disagreement severe-error AUROC$_{\mathrm{low}}$ across the 21 evaluable endpoints (ahead of both zero-parameter rivals and the supervised OOF-residual models at $0.686$) and applies directly to regression tasks without modification (outperforming $U_{\mathrm{dis}}$ on $6/9$ regression endpoints, while supervised Ridge attains lower regression Rel-AURC).}
\label{tab:uq_extra}
\vskip 0.08in
\begin{center}
\begin{scriptsize}
\setlength{\tabcolsep}{4.0pt}
\begin{tabular}{lcccccc}
\toprule
\textbf{Uncertainty Signal / Configuration} & \textbf{AURC$\downarrow$} & \textbf{Red80$\uparrow$} & \textbf{$\rho$$\uparrow$} & \textbf{Sev.@30$\uparrow$} & \textbf{$\rho_{\mathrm{low}}$$\uparrow$} & \textbf{AUC$_{\mathrm{low}}$$\uparrow$} \\
\midrule
\multicolumn{7}{c}{\textit{All 22 TDC-ADMET Endpoints (Unsupervised \& Supervised Error Predictors)}} \\
\midrule
\textbf{Multi-Paradigm $U_{\mathrm{scaf}}$ (0-param)} & 0.832 & +13.9\% & +0.525 & 55.1\% & \textbf{+0.513} & \textbf{0.696} \\
ANOVA Total $U_{\mathrm{tot}}$ (0-param) & 0.836 & +13.2\% & +0.504 & 56.7\% & +0.427 & 0.694 \\
Final-Stacked Fold Variance $U_{\mathrm{stack}}$ & 0.841 & +13.5\% & +0.453 & 54.1\% & +0.415 & 0.676 \\
Best Single-Expert Fold Variance & 0.851 & +12.5\% & +0.462 & 52.2\% & +0.447 & 0.657 \\
MiniMol-Only Fold Variance & 0.862 & +11.9\% & +0.435 & 50.7\% & +0.383 & 0.666 \\
MapLight-Only Fold Variance & 0.873 & +10.5\% & +0.426 & 48.1\% & +0.413 & 0.638 \\
Supervised OOF-Residual Ridge & 0.847 & +12.8\% & +0.513 & 50.9\% & +0.466 & 0.686 \\
Supervised OOF-Residual CatBoost & \textbf{0.818} & \textbf{+15.5\%} & \textbf{+0.534} & \textbf{59.4\%} & +0.456 & 0.686 \\
Weighted Cross-Paradigm Dis. ($U_{\mathrm{dis}}$) & 0.855 & +12.1\% & +0.434 & 52.4\% & +0.246 & 0.635 \\
1-NN AD Distance (MiniMol) & 0.947 & +4.2\% & +0.186 & 37.5\% & +0.176 & 0.578 \\
1-NN AD Distance (Morgan) & 0.960 & +2.6\% & +0.164 & 37.5\% & +0.154 & 0.572 \\
\midrule
\multicolumn{7}{c}{\textit{Classification Subset (13 Endpoints; Includes Predictive Entropy \& BALD Mutual Info)}} \\
\midrule
\textbf{Multi-Paradigm $U_{\mathrm{scaf}}$} & 0.792 & +17.1\% & +0.704 & 60.9\% & +0.723 & \textbf{0.729} \\
Predictive Entropy $H(\hat{p})$ (aleatoric) & \textbf{0.758} & \textbf{+21.0\%} & \textbf{+0.834} & 63.8\% & \textbf{+0.901} & 0.720 \\
BALD Mutual Information (epistemic) & 0.822 & +14.0\% & +0.564 & 57.1\% & +0.299 & 0.686 \\
Supervised OOF-Residual CatBoost & 0.771 & +19.9\% & +0.713 & \textbf{64.8\%} & +0.623 & 0.692 \\
Final-Stacked Fold Variance $U_{\mathrm{stack}}$ & 0.792 & +17.6\% & +0.624 & 61.1\% & +0.592 & 0.712 \\
Weighted Disagreement ($U_{\mathrm{dis}}$) & 0.817 & +14.4\% & +0.584 & 56.7\% & +0.324 & 0.667 \\
\midrule
\multicolumn{7}{c}{\textit{Regression Subset (9 Endpoints: 5 MAE + 4 Spearman)}} \\
\midrule
\textbf{Multi-Paradigm $U_{\mathrm{scaf}}$ (0-param)} & 0.890 & +9.4\% & +0.265 & 46.7\% & +0.210 & 0.652 \\
ANOVA Total $U_{\mathrm{tot}}$ (0-param) & 0.889 & \textbf{+9.7\%} & +0.270 & \textbf{51.5\%} & +0.210 & 0.648 \\
Supervised OOF-Residual Ridge & \textbf{0.882} & +9.6\% & \textbf{+0.290} & 48.5\% & \textbf{+0.227} & \textbf{0.677} \\
Final-Stacked Fold Variance $U_{\mathrm{stack}}$ & 0.912 & +7.5\% & +0.207 & 43.9\% & +0.159 & 0.628 \\
Best Single-Expert Fold Variance & 0.913 & +8.4\% & +0.190 & 43.0\% & +0.121 & 0.595 \\
Weighted Disagreement ($U_{\mathrm{dis}}$) & 0.909 & +8.8\% & +0.216 & 46.4\% & +0.133 & 0.592 \\
\midrule
\multicolumn{7}{c}{\textit{4-Way Arbitration--UQ Coupling Ablation (All 22 Endpoints)}} \\
\midrule
Aligned Mean + Uniform Fold $U_{\mathrm{scaf}}$ & 0.830 & +14.0\% & +0.514 & 53.9\% & +0.495 & 0.690 \\
Matched Linear Stack + Uniform Fold $U_{\mathrm{scaf}}$ & 0.837 & +13.3\% & +0.511 & 53.4\% & +0.486 & 0.691 \\
Global Non-Neg.\ Stack + Weighted Fold $U_{\mathrm{scaf}}$ & 0.833 & +13.9\% & +0.524 & 55.3\% & +0.512 & 0.696 \\
\textbf{Full \textsc{SCADA} (Local Probe + Weighted $U_{\mathrm{scaf}}$)} & 0.832 & +13.9\% & +0.525 & 55.1\% & +0.513 & 0.696 \\
\bottomrule
\end{tabular}
\end{scriptsize}
\end{center}
\end{table}

\begin{table}[ht]
\caption{Mechanism diagnostics across TDC-ADMET endpoints. \textbf{Top:} Classification alignment mechanism (13 binary tasks), isolating raw-probability stacking, equally tuned raw-logit stacking (same unregularized function class), and Platt log-odds stacking. \textbf{Middle:} Averaging-order and mixture-center check across 22 tasks ($|\mathrm{TTA}{-}\mathrm{ATT}|/\sigma_y$ mean 0.014, $|\mathrm{Mix}{-}\mathrm{Dep}|/\sigma_y$ mean 0.137), confirming $U_{\mathrm{scaf}}$ leads across all three denominators (with $U_{\mathrm{scaf}} \succ U_{\mathrm{stack}} \succ U_{\mathrm{dis}}$ on both deployed and matched denominators). \textbf{Bottom:} Multi-threshold disagreement sweep ($U_{\mathrm{dis}}^{\mathrm{unw}} \le Q_q$, 2{,}000-resample paired bootstrap 95\% CIs for $U_{\mathrm{scaf}} - U_{\mathrm{dis}}$).}
\label{tab:mechanism_diag}
\vskip 0.08in
\begin{center}
\begin{scriptsize}
\setlength{\tabcolsep}{3.8pt}
\begin{tabular}{lccccc}
\toprule
\multicolumn{6}{c}{\textit{A. Classification Alignment Mechanism (13 Binary Endpoints; Mean AUROC/AUPRC $\uparrow$)}} \\
\midrule
\textbf{Method} & \textbf{Raw Prob} & \textbf{Raw Logit} & \textbf{Platt Log-Odds} & \textbf{Platt vs.\ Raw Prob} & \textbf{Platt vs.\ Raw Logit} \\
\midrule
Equal-Weight Mean & 0.8163 & 0.8182 & \textbf{0.8201} & +0.67\% (10/13) & +0.40\% (9/13) \\
Tuned Non-Neg.\ Stack & 0.8211 & 0.8219 & \textbf{0.8244} & +0.63\% (11/13) & +0.42\% (7/13) \\
\midrule
\multicolumn{6}{c}{\textit{B. Transform/Averaging Order \& Mixture-Center Check (22 Endpoints; Rel-AURC $\downarrow$ / AUC$_{\mathrm{low}}$ $\uparrow$)}} \\
\midrule
\textbf{Error Denominator} & \textbf{$U_{\mathrm{scaf}}$ AURC} & \textbf{$U_{\mathrm{stack}}$ AURC} & \textbf{$U_{\mathrm{dis}}$ AURC} & \textbf{$U_{\mathrm{scaf}}$ AUC$_{\mathrm{low}}$} & \textbf{$U_{\mathrm{dis}}$ AUC$_{\mathrm{low}}$} \\
\midrule
Deployed (Avg-then-Transform) & \textbf{0.8320} & 0.8413 & 0.8547 & \textbf{0.6959} & 0.6350 \\
Matched (Transform-then-Avg) & \textbf{0.8315} & 0.8407 & 0.8520 & \textbf{0.6954} & 0.6355 \\
Calibrated Mixture Center $\bar{f}(x)$ & \textbf{0.8281} & 0.8485 & 0.8475 & \textbf{0.6943} & 0.6412 \\
\midrule
\multicolumn{6}{c}{\textit{C. Multi-Threshold Disagreement Sweep ($U_{\mathrm{dis}}^{\mathrm{unw}} \le Q_q$; All 22 Endpoints)}} \\
\midrule
\textbf{Quantile $q$} & \textbf{$U_{\mathrm{scaf}}$ $\rho_q$} & \textbf{$U_{\mathrm{dis}}$ $\rho_q$} & \textbf{$\Delta\rho_q$ 95\% CI} & \textbf{$U_{\mathrm{scaf}}$ AUC$_q$} & \textbf{$U_{\mathrm{dis}}$ AUC$_q$} \\
\midrule
25\% & \textbf{0.477} & 0.081 & $[+0.256, +0.529]$ & \textbf{0.623} & 0.564 \\
33\% & \textbf{0.486} & 0.163 & $[+0.207, +0.442]$ & \textbf{0.645} & 0.620 \\
50\% (Med.) & \textbf{0.513} & 0.246 & $[+0.182, +0.357]$ & \textbf{0.696} & 0.635 \\
67\% & \textbf{0.519} & 0.342 & $[+0.119, +0.236]$ & \textbf{0.727} & 0.684 \\
100\% (Full) & \textbf{0.525} & 0.434 & $[+0.057, +0.126]$ & \textbf{0.718} & 0.700 \\
\bottomrule
\end{tabular}
\end{scriptsize}
\end{center}
\end{table}

\begin{table}[ht]
\caption{Additional robustness controls across 22 TDC-ADMET endpoints. Top: Novelty-stratified Rel-AURC ($\downarrow$) across Tanimoto nearest-neighbor terciles. Middle: Dual-manifold kernel bandwidth sensitivity $(h_{\mathrm{tan}}, h_{\mathrm{mm}})$ (mean raw metric across 22 tasks and $U_{\mathrm{scaf}}$ Rel-AURC). Bottom: Classification Stage-1 alignment comparison across the 13 AUROC/AUPRC endpoints.}
\label{tab:controls_extra}
\vskip 0.08in
\begin{center}
\begin{scriptsize}
\begin{tabular}{lccc}
\toprule
\textbf{Novelty-Stratified UQ (Rel-AURC $\downarrow$)} & \textbf{In-Domain} & \textbf{Moderate} & \textbf{Novel} \\
\midrule
\textbf{Multi-Paradigm $U_{\mathrm{scaf}}$} & \textbf{0.802} & \textbf{0.856} & \textbf{0.845} \\
ANOVA Total $U_{\mathrm{tot}}$ & 0.804 & 0.862 & 0.855 \\
Final-Stack $U_{\mathrm{stack}}$ & 0.815 & 0.857 & 0.854 \\
Best Single Fold & 0.828 & 0.868 & 0.864 \\
OOF-Residual Ridge & 0.834 & 0.870 & 0.865 \\
Weighted Dis. ($U_{\mathrm{dis}}$) & 0.828 & 0.882 & 0.869 \\
\midrule
\textbf{Kernel Bandwidth $(h_{\mathrm{tan}}, h_{\mathrm{mm}})$} & \textbf{22-Task Mean} & \textbf{Rel-AURC ($U_{\mathrm{scaf}}$)} & \textbf{Note} \\
\midrule
$(0.15,0.10)$ & 1.0104 & 0.8324 & Sweep \\
$(0.25,0.15)$ & 1.0104 & 0.8320 & Default \\
$(0.35,0.20)$ & 1.0101 & 0.8324 & Sweep \\
$(0.50,0.30)$ & 1.0103 & 0.8325 & Sweep \\
\midrule
\textbf{Clf.\ Alignment (13 AUROC/AUPRC)} & \textbf{Mean Score $\uparrow$} & \textbf{Smooth / Monotone} & \textbf{Log-Odds Additivity} \\
\midrule
Unaligned Probabilities & 0.8211 & Yes & No \\
\textbf{Platt Log-Odds (Default)} & 0.8244 & Yes & Yes (Prop.~\ref{prop:align}) \\
Isotonic Regression & \textbf{0.8265} & Stepwise & No \\
\bottomrule
\end{tabular}
\end{scriptsize}
\end{center}
\end{table}

\begin{table}[ht]
\caption{Nested-OOF residual fusion across 22 TDC-ADMET endpoints (Panel~A; 6-paradigm base/test predictions, with inner ANOVA features computed from the 5 non-D-MPNN paradigms over 4 nested scaffold folds inside $\mathcal{D}_{\mathrm{tv}}\setminus F_k$; matched-run $U_{\mathrm{scaf}}$ attains $0.827$ Rel-AURC and $0.700$ $\mathrm{AUC}_{\mathrm{low}}$ vs.\ $0.832$/$0.696$ in Table~\ref{tab:selective}) and binary 0--1 / probit-marginalization comparison across 13 binary endpoints (Panel~B). \textbf{Panel~A:} Adding nested-OOF ANOVA features ($U_{\mathrm{scaf}}, U_{\mathrm{stack}}, U_{\mathrm{cancel}}$) to linear OOF-Res.\ Ridge (\emph{Ridge + ANOVA}) significantly improves all five metrics across 22 tasks (Rel-AURC $18/22$, two-sided $p{=}5.9{\times}10^{-4}$; $\mathrm{AUC}_{\mathrm{low}}$ $15/21$, $p{=}0.018$). Equal OOF-standardized single-query fusion (\emph{Ridge + $U_{\mathrm{scaf}}$}) matches nonlinear OOF-Res.\ CatBoost globally ($0.817$ vs.\ $0.813$, $13/22$), beats it significantly on blind-spot $\mathrm{AUC}_{\mathrm{low}}$ ($0.717$ vs.\ $0.679$, $15/21$, $p{=}0.010$) and $\rho_{\mathrm{low}}$ ($+0.551$ vs.\ $+0.481$, $p{=}0.046$), and leads all five displayed regression metrics (plus Red80; beating CatBoost on Rel-AURC $7/9$, $p{=}0.039$, and beating Ridge [$8/9$, $p{=}0.027$], CatBoost [$7/9$, $p{=}0.027$], and standalone $U_{\mathrm{scaf}}$ [$9/9$, $p{=}0.0039$] on regression $\mathrm{AUC}_{\mathrm{low}}$). Adding the same features to nonlinear 250-tree CatBoost (\emph{CatBoost + ANOVA}) does not improve global Rel-AURC ($p{=}0.14$), mirroring the Stage-2 parsimony threshold. \textbf{Panel~B:} On 13 binary endpoints, calibrated single-pass $H(\hat{p})$ leads both soft-$|y{-}\hat{p}|$ and true 0--1 misclassification risk (including low-disagreement (LowDis) and above-median-confidence (HiConf, $\max(\hat{p},1{-}\hat{p})$) misclassification AUROC, plus novel-tercile NLL (Nov-NLL)), while zero-parameter MacKay probit marginalization $H_{\mathrm{scaf}}{=}H(\sigma(\hat{z}/\sqrt{1+\frac{\pi}{8}S_{\mathcal{A}}^2 V_{\mathrm{scaf}}^{(z)}}))$ is neutral on Rel-AURC ($0.7539$ vs.\ $0.7540$) and slightly increases NLL ($0.4169$ vs.\ $0.4159$, $p{=}0.027$), confirming the Delta-Method aleatoric boundary.}
\label{tab:nested_oof_comp}
\vskip 0.06in
\begin{center}
\resizebox{\textwidth}{!}{\begin{tabular}{l|ccccc|ccccc}
\toprule
\multicolumn{11}{l}{\textbf{Panel A: Nested-OOF Supervised Residual and ANOVA Feature Fusion}} \\
\midrule
 & \multicolumn{5}{c|}{\textbf{All 22 TDC Endpoints}} & \multicolumn{5}{c}{\textbf{9 Continuous Regression Endpoints}} \\
\textbf{Uncertainty Estimator} & \textbf{AURC$\downarrow$} & \textbf{$\rho$$\uparrow$} & \textbf{Sev.@30$\uparrow$} & \textbf{$\rho_{\mathrm{low}}$$\uparrow$} & \textbf{AUC$_{\mathrm{low}}$$\uparrow$} & \textbf{AURC$\downarrow$} & \textbf{$\rho$$\uparrow$} & \textbf{Sev.@30$\uparrow$} & \textbf{$\rho_{\mathrm{low}}$$\uparrow$} & \textbf{AUC$_{\mathrm{low}}$$\uparrow$} \\
\midrule
Zero-Param.\ $U_{\mathrm{scaf}}$ (6-paradigm) & 0.827 & +0.526 & 55.5\% & +0.512 & 0.700 & 0.882 & +0.280 & 48.5\% & +0.231 & 0.663 \\
OOF-Res.\ Ridge (base: $Z, U_{\mathrm{dis}}, D$) & 0.843 & +0.520 & 51.7\% & +0.482 & 0.688 & 0.878 & +0.302 & 49.6\% & +0.268 & 0.672 \\
\textbf{OOF-Res.\ Ridge + ANOVA (nested)} & 0.816 & \textbf{+0.575} & 56.4\% & +0.543 & 0.711 & 0.870 & +0.321 & 50.4\% & +0.289 & 0.687 \\
\textbf{OOF-Res.\ Ridge + $U_{\mathrm{scaf}}$ (50/50 std.\ fusion)} & 0.817 & +0.572 & 57.0\% & \textbf{+0.551} & \textbf{0.717} & \textbf{0.864} & \textbf{+0.330} & \textbf{52.9\%} & \textbf{+0.291} & \textbf{0.704} \\
OOF-Res.\ CatBoost (base: $Z, U_{\mathrm{dis}}, D$) & \textbf{0.813} & +0.555 & 56.9\% & +0.481 & 0.679 & 0.882 & +0.288 & 48.4\% & +0.233 & 0.664 \\
OOF-Res.\ CatBoost + ANOVA (nested) & 0.817 & +0.546 & \textbf{58.2\%} & +0.477 & 0.692 & 0.883 & +0.278 & 51.3\% & +0.230 & 0.666 \\
\midrule
\multicolumn{11}{l}{\textbf{Panel B: Binary 0--1 Misclassification Risk \& MacKay Probit-Marginalized Entropy Diagnostic (13 Binary TDC Endpoints)}} \\
\midrule
 & \multicolumn{4}{c|}{\textbf{True 0--1 Misclassification ($\mathbb{I}[\hat{y}{\neq}y]$)}} & \multicolumn{6}{c}{\textbf{Soft-$|y{-}\hat{p}|$ Selective Risk \& OOD Calibration}} \\
\textbf{Binary Estimator} & \textbf{0--1 AURC$\downarrow$} & \textbf{0--1 AUC$\uparrow$} & \textbf{LowDis AUC$\uparrow$} & \textbf{HiConf AUC$\uparrow$} & \textbf{Soft AURC$\downarrow$} & \textbf{Soft $\rho$$\uparrow$} & \textbf{AUC$_{\mathrm{low}}$$\uparrow$} & \textbf{NLL$\downarrow$} & \textbf{Brier$\downarrow$} & \textbf{Nov-NLL$\downarrow$} \\
\midrule
Weighted Disagreement ($U_{\mathrm{dis}}$) & 0.679 & 0.733 & 0.690 & 0.583 & 0.814 & +0.595 & 0.706 & --- & --- & --- \\
Stacked Fold Std.\ ($U_{\mathrm{stack}}$) & 0.664 & 0.739 & 0.700 & 0.603 & 0.784 & +0.648 & 0.721 & --- & --- & --- \\
Scaffold-Fold Std.\ ($U_{\mathrm{scaf}}$, prob.\ space) & 0.666 & 0.742 & 0.715 & 0.595 & 0.789 & +0.697 & \textbf{0.729} & --- & --- & --- \\
Log-Odds Fold Std.\ ($U_{\mathrm{scaf}}^{(z)}$, logit space) & 0.792 & 0.657 & 0.607 & 0.553 & --- & --- & --- & --- & --- & --- \\
Calibrated Entropy $H(\hat{p})$ (point $\hat{p}$) & \textbf{0.586} & \textbf{0.785} & \textbf{0.732} & \textbf{0.607} & 0.7540 & \textbf{+0.833} & 0.725 & \textbf{0.4159} & \textbf{0.1333} & \textbf{0.4465} \\
Probit-Marginalized $H_{\mathrm{scaf}}$ ($\hat{p}_{\mathrm{scaf}}$) & --- & --- & --- & --- & \textbf{0.7539} & +0.833 & 0.725 & 0.4169 & 0.1336 & 0.4474 \\
\bottomrule
\end{tabular}}
\end{center}
\end{table}

\FloatBarrier
\section{External Non-TDC Binary and Regression Uncertainty Validation}
\label{app:molnet_uq}

To verify whether our uncertainty and split-conformal findings replicate outside TDC-ADMET across both classification and continuous regression, we evaluate our single-query inference pipeline across:
(i) four complete non-TDC MoleculeNet binary benchmarks (BACE: $1$ assay, $1{,}513$ compounds, $1.5\%$ SMILES overlap with TDC; ClinTox: $2$; SIDER: $27$; Tox21: $12$) against all epistemic, Bayesian, entropy, and supervised OOF-residual baselines (excluding BBBP due to $1{,}975/1{,}975$ structural identity with TDC BBB-Martins); and
(ii) three external regression benchmarks (BACE-pIC50: $N{=}1{,}513$, $1.5\%$ TDC overlap; QM7: $N{=}6{,}834$, $7.1\%$ overlap, quantum DFT atomization energy; FreeSolv: $N{=}642$, distinct hydration-free-energy target with $87.1\%$ molecule overlap with AqSolDB; excluding ESOL due to $99.1\%$ structural overlap with TDC AqSolDB), including 3-seed fixed-score independent-scaffold split conformal 90\% intervals.
Table~\ref{tab:molnet_uq} reports the full binary and regression validation suite.

\begin{table}[ht]
\caption{Complete external non-TDC uncertainty and split-conformal validation across 42 MoleculeNet binary assays (Panel~A) and three continuous regression benchmarks (Panel~B; 5 non-D-MPNN paradigms, strict 80/20 Bemis--Murcko scaffold split per benchmark; BBBP [$100\%$ TDC BBB overlap] and ESOL [$99.1\%$ TDC Solubility overlap] are excluded from external evaluation). \textbf{Panel~A (42 Binary Assays: BACE [1], ClinTox [2], SIDER [27], Tox21 [12]):} Zero-parameter $U_{\mathrm{scaf}}$ beats every epistemic and ensemble baseline ($U_{\mathrm{dis}}$ $33/42$, two-sided $p{=}8.9{\times}10^{-5}$; Best Single Fold $32/42$, $p{=}4.0{\times}10^{-4}$; BALD MI $32/42$, $p{=}2.1{\times}10^{-4}$; $U_{\mathrm{stack}}$ $28/42$, $p{=}0.092$) and beats supervised OOF-Res.\ CatBoost on Sev.@30 ($58.7\%$ vs.\ $54.2\%$, $p{=}0.030$). Dataset-level hierarchical bootstrap ($B{=}10{,}000$) vs.\ $U_{\mathrm{dis}}$ yields 95\% CIs excluding zero for $U_{\mathrm{tot}}$ Rel-AURC ($[+0.007, +0.024]$, $P_{>0}{=}0.998$), $U_{\mathrm{scaf}}$ Sev.@30 ($[+2.4, +9.3]$~pp), and 4-dataset macro $\mathrm{AUC}_{\mathrm{low}}$ ($[+0.049, +0.394]$ for $U_{\mathrm{scaf}}$, $[+0.054, +0.230]$ for $U_{\mathrm{tot}}$), whereas the 4-dataset Rel-AURC interval for $U_{\mathrm{scaf}}$ spans $[-0.022, +0.030]$. Replicating TDC-13, calibrated binary $H(\hat{p})$ leads binary Rel-AURC ($40/42$, $p{=}9.9{\times}10^{-9}$) and probit marginalization $H_{\mathrm{scaf}}$ ties $H(\hat{p})$. \textbf{Panel~B (3 External Regression Benchmarks):} BACE-pIC50 ($N_{\mathrm{te}}{=}303$, $134$ test scaffolds, $1.5\%$ TDC SMILES overlap), QM7 ($N_{\mathrm{te}}{=}1{,}367$, $746$ scaffolds, $7.1\%$ overlap), and FreeSolv ($N_{\mathrm{te}}{=}152$, $1$ benzene-core test scaffold, $87.1\%$ molecule overlap with AqSolDB under a distinct hydration-free-energy target). Zero-parameter $U_{\mathrm{scaf}}$/$U_{\mathrm{tot}}$ beats all epistemic and supervised OOF-residual baselines ($3/3$) and cuts 3-seed fixed-score independent-scaffold split-conformal 90\% Interval Scores on all three benchmarks (Rel.\ IS vs.\ Absolute: $0.962\times$ BACE-pIC50, $0.805\times$ QM7, $0.838\times$ FreeSolv; vs.\ Disagreement $1.022\times, 0.854\times, 1.041\times$).}
\label{tab:molnet_uq}
\vskip 0.06in
\begin{center}
\resizebox{\textwidth}{!}{\begin{tabular}{l|cccc|ccc}
\toprule
\multicolumn{8}{l}{\textbf{Panel A: 42 External Non-TDC MoleculeNet Binary Assays (Full Baseline Suite)}} \\
\midrule
 & \multicolumn{4}{c|}{\textbf{42-Assay Mean}} & \multicolumn{3}{c}{\textbf{4-Dataset Macro Mean}} \\
\textbf{Uncertainty Signal} & \textbf{AURC$\downarrow$} & \textbf{Sev.@30$\uparrow$} & \textbf{$\rho$$\uparrow$} & \textbf{AUC$_{\mathrm{low}}$$\uparrow$} & \textbf{AURC$\downarrow$} & \textbf{Sev.@30$\uparrow$} & \textbf{AUC$_{\mathrm{low}}$$\uparrow$} \\
\midrule
Weighted Disagreement ($U_{\mathrm{dis}}$) & 0.842 & 53.8\% & +0.430 & 0.571 & 0.749 & 62.4\% & 0.564 \\
BALD Mutual Information & 0.834 & 55.6\% & +0.480 & 0.592 & 0.750 & 61.9\% & 0.591 \\
Best Single Expert Fold & 0.843 & 54.4\% & +0.486 & 0.634 & 0.750 & 63.6\% & 0.745 \\
Stacked Fold Std.\ ($U_{\mathrm{stack}}$) & 0.825 & 57.3\% & +0.510 & 0.630 & 0.723 & 67.5\% & 0.750 \\
\textbf{Scaffold-Fold ($U_{\mathrm{scaf}}$, 0-param.)} & \textbf{0.823} & \textbf{58.7\%} & \textbf{+0.617} & \textbf{0.638} & 0.738 & \textbf{67.6\%} & \textbf{0.766} \\
\textbf{ANOVA Total ($U_{\mathrm{tot}}$, 0-param.)} & 0.824 & 57.6\% & +0.565 & 0.629 & 0.733 & \textbf{67.6\%} & 0.709 \\
\midrule
OOF-Res.\ CatBoost (supervised) & 0.825 & 54.2\% & +0.543 & 0.608 & 0.717 & 71.2\% & 0.751 \\
OOF-Res.\ Ridge (supervised) & 0.808 & 56.8\% & +0.685 & 0.652 & 0.719 & 69.5\% & 0.732 \\
Calibrated Binary Entropy $H(\hat{p})$ & \textbf{0.800} & 56.8\% & \textbf{+0.776} & \textbf{0.657} & 0.699 & \textbf{77.4\%} & \textbf{0.800} \\
Probit-Marginalized $H_{\mathrm{scaf}}$ & \textbf{0.800} & 56.9\% & \textbf{+0.776} & 0.656 & \textbf{0.698} & \textbf{77.4\%} & 0.799 \\
\midrule
\multicolumn{8}{l}{\textbf{Panel B: 3 External Non-TDC Regression Benchmarks (Selective Risk \& 3-Seed Independent Split Conformal)}} \\
\midrule
\textbf{Benchmark / Signal} & \textbf{AURC$\downarrow$} & \textbf{Red80$\uparrow$} & \textbf{$\rho$$\uparrow$} & \textbf{Sev.@30$\uparrow$} & \textbf{$\rho_{\mathrm{low}}$$\uparrow$} & \textbf{AUC$_{\mathrm{low}}$$\uparrow$} & \textbf{Conf.\ Rel-IS$\downarrow$ (NovCov)} \\
\midrule
\multicolumn{8}{l}{\textit{BACE-pIC50 (Enzyme potency, $N_{\mathrm{te}}{=}303$, $134$ scaffolds, $1.5\%$ TDC overlap, SCADA MAE $= 0.548$)}} \\
Weighted Disagreement ($U_{\mathrm{dis}}$) & 0.897 & +10.5\% & +0.231 & 52.5\% & +0.045 & 0.484 & 1.022$\times$ (95.4\%) \\
Stacked Fold / Best Single Fold & 0.905 / 0.928 & +10.3 / +7.7\% & +0.198 / +0.139 & 52.5 / 41.0\% & +0.197 / +0.126 & \textbf{0.688} / 0.537 & --- \\
OOF-Res.\ Ridge / CatBoost & 0.903 / 0.912 & +8.5 / +8.8\% & +0.263 / +0.212 & 50.8 / 45.9\% & +0.141 / +0.163 & 0.565 / 0.636 & --- \\
\textbf{Scaffold-Fold ($U_{\mathrm{scaf}}$) / ANOVA ($U_{\mathrm{tot}}$)} & \textbf{0.865} / 0.876 & \textbf{+12.9} / +12.0\% & +0.276 / \textbf{+0.290} & 55.7 / \textbf{57.4\%} & \textbf{+0.231} / +0.183 & 0.677 / 0.638 & 0.969$\times$ / \textbf{0.962$\times$} (95.4\%) \\
\midrule
\multicolumn{8}{l}{\textit{QM7 (Quantum atomization energy, $N_{\mathrm{te}}{=}1{,}367$, $746$ scaffolds, $7.1\%$ TDC overlap, SCADA MAE $= 38.09$)}} \\
Weighted Disagreement ($U_{\mathrm{dis}}$) & 0.651 & +35.1\% & +0.382 & 65.7\% & +0.196 & 0.616 & 0.854$\times$ (86.9\%) \\
Stacked Fold / Best Single Fold & 0.564 / 0.657 & +45.1 / +34.7\% & +0.459 / +0.406 & 73.7 / 63.5\% & +0.289 / +0.283 & 0.714 / 0.698 & --- \\
OOF-Res.\ Ridge / CatBoost & 0.664 / 0.629 & +32.9 / +37.0\% & +0.376 / +0.443 & 59.1 / 62.4\% & +0.258 / +0.327 & 0.647 / 0.681 & --- \\
\textbf{Scaffold-Fold ($U_{\mathrm{scaf}}$) / ANOVA ($U_{\mathrm{tot}}$)} & \textbf{0.522} / 0.553 & \textbf{+47.4} / +45.5\% & \textbf{+0.528} / +0.489 & \textbf{78.8} / 75.2\% & \textbf{+0.388} / +0.334 & \textbf{0.799} / 0.742 & 0.815$\times$ / \textbf{0.805$\times$} (87.6\%) \\
\midrule
\multicolumn{8}{l}{\textit{FreeSolv (Hydration free energy, $N_{\mathrm{te}}{=}152$, $1$ benzene scaffold, $87.1\%$ AqSolDB molecule overlap, MAE $= 0.873$)}} \\
Weighted Disagreement ($U_{\mathrm{dis}}$) & 0.853 & +15.2\% & +0.260 & \textbf{54.8\%} & $-$0.006 & 0.540 & 1.041$\times$ (74.5\%) \\
Stacked Fold / Best Single Fold & 0.868 / 0.863 & +12.2 / +10.8\% & +0.436 / +0.432 & 45.2 / 51.6\% & +0.383 / +0.404 & 0.790 / \textbf{0.798} & --- \\
OOF-Res.\ Ridge / CatBoost & 0.865 / 0.853 & +9.9 / +10.0\% & +0.315 / +0.354 & 41.9 / 51.6\% & +0.229 / +0.286 & 0.610 / 0.679 & --- \\
\textbf{Scaffold-Fold ($U_{\mathrm{scaf}}$) / ANOVA ($U_{\mathrm{tot}}$)} & 0.849 / \textbf{0.827} & +8.1 / \textbf{+16.6\%} & \textbf{+0.486} / +0.432 & 45.2 / \textbf{54.8\%} & \textbf{+0.424} / +0.283 & 0.771 / 0.767 & \textbf{0.838$\times$} / 0.882$\times$ (77.1\%) \\
\bottomrule
\end{tabular}}
\end{center}
\end{table}

\FloatBarrier
\section{Arbitrator-Nested Cross-Conformal Comparison, Fallback, and Sensitivity}
\label{app:conformal}

\begin{figure}[ht]
  \centering
  \includegraphics[width=0.92\textwidth]{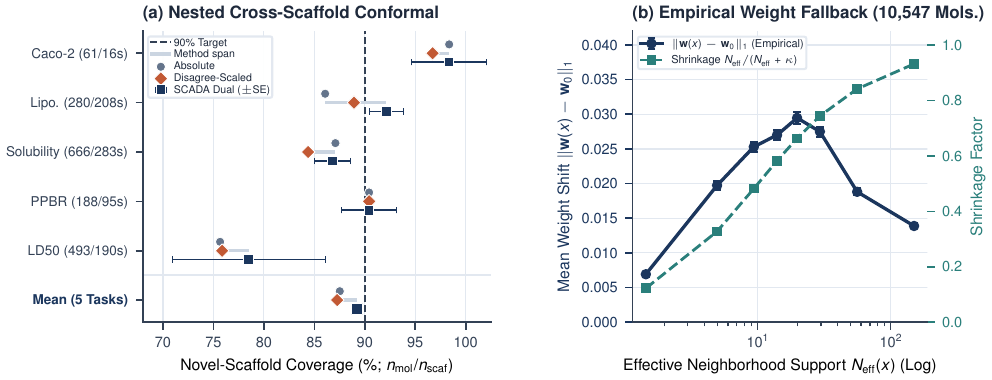}
  \caption{(a) Arbitrator-nested disjoint-scaffold $90\%$ conformal conditional coverage on the novel-scaffold tercile across the five MAE endpoints, with molecule/unique-scaffold counts, method span connectors, and 1{,}000-resample scaffold-clustered bootstrap $\pm 1$ SE bars on \method{} Dual. (b) Empirical weight-fallback behavior across all $10{,}547$ held-out molecules on the 16 active-local endpoints: in the lowest-support octile (mean $N_{\mathrm{eff}}{=}1.45$), empirical $\ell_1$ weight shift drops to $0.007$.}
  \label{fig:conformal_fallback}
\end{figure}

Complementing our primary fixed-score independent-scaffold split conformal evaluation in Table~\ref{tab:conformal}, Table~\ref{tab:conformal_nested} and Figure~\ref{fig:conformal_fallback}(a) report arbitrator-nested disjoint-scaffold cross-conformal results refitting all arbitration/scaling parameters on $\mathcal{D}_{\mathrm{tv}}\setminus F_k$ over precomputed 5-fold base OOF predictions (with 1{,}000-resample scaffold-clustered bootstrap SEs).
Figure~\ref{fig:conformal_fallback}(b) verifies empirical weight fallback across all $10{,}547$ held-out molecules on the 16 active-local tasks, and Table~\ref{tab:kappa} reports sensitivity over shrinkage prior $\kappa$ and conformal temperature $\gamma$.

\begin{table}[ht]
\caption{Arbitrator-nested disjoint-scaffold 90\% conformal intervals on the five TDC MAE endpoints (arbitration/scaling refitted on held-in folds over precomputed 5-fold base OOF predictions). Row labels give novel-tercile molecules/scaffolds; parentheses give 1{,}000-resample scaffold-clustered bootstrap SE (pp); bottom row gives relative whole-test IS vs.\ Absolute.}
\label{tab:conformal_nested}
\vskip 0.08in
\begin{center}
\begin{scriptsize}
\setlength{\tabcolsep}{3.0pt}
\begin{tabular}{l|ccc|ccc|ccc}
\toprule
 & \multicolumn{3}{c|}{\textbf{Absolute}} & \multicolumn{3}{c|}{\textbf{Disagree.}} & \multicolumn{3}{c}{\textbf{SCADA Dual}} \\
\textbf{Task} ($n$/s) & All & Nov. & IS$\downarrow$ & All & Nov. & IS$\downarrow$ & All & Nov.(SE) & IS$\downarrow$ \\
\midrule
Caco-2 (61/16) & 97.8 & 98.4 & \textbf{1.58} & 96.2 & 96.7 & 1.65 & 95.6 & 98.4(3.7) & 1.74 \\
Lipo. (280/208) & 92.3 & 86.1 & 2.47 & 92.9 & 88.9 & 2.42 & 92.0 & 92.1(1.7) & \textbf{2.31} \\
Solub. (666/283) & 90.5 & 87.1 & 4.54 & 87.8 & 84.4 & 4.35 & 88.4 & 86.8(1.8) & \textbf{4.23} \\
PPBR (188/95) & 93.0 & 90.4 & 56.54 & 91.8 & 90.4 & \textbf{52.69} & 90.9 & 90.4(2.7) & 53.01 \\
LD50 (493/190) & 81.6 & 75.7 & 4.17 & 81.3 & 75.9 & 4.16 & 81.2 & 78.5(7.6) & \textbf{4.01} \\
\midrule
\textbf{Mean} & 91.0 & 87.5 & 1.000$\times$ & 90.0 & 87.3 & 0.983$\times$ & 89.6 & \textbf{89.2} & \textbf{0.974$\times$} \\
\bottomrule
\end{tabular}
\end{scriptsize}
\end{center}
\end{table}

\begin{table}[ht]
\caption{Hyperparameter sensitivity of \textsc{SCADA} across all 22 TDC-ADMET endpoints. Top: James--Stein shrinkage prior $\kappa$ across a $25\times$ range (local modulation active on 16/22 endpoints at default $\kappa{=}10$). Bottom: Log-Sum-Exp temperature $\gamma$ for arbitrator-nested cross-scaffold conformal calibration on the five MAE endpoints (default $\gamma{=}1.2$).}
\label{tab:kappa}
\vskip 0.08in
\begin{center}
\begin{small}
\begin{tabular}{lccccc}
\toprule
\textbf{Shrinkage $\kappa$} & $\kappa{=}2$ & $\kappa{=}5$ & $\kappa{=}10$ (Def.) & $\kappa{=}20$ & $\kappa{=}50$ \\
\midrule
Mean AUROC (8 tasks) $\uparrow$ & 0.8686 & 0.8684 & 0.8682 & 0.8682 & 0.8682 \\
Mean AUPRC (5 tasks) $\uparrow$ & 0.7545 & 0.7543 & 0.7543 & 0.7544 & 0.7544 \\
Mean MAE (5 tasks) $\downarrow$ & 1.7910 & 1.7914 & 1.7916 & 1.7916 & 1.7916 \\
Mean Spearman (4 tasks) $\uparrow$ & 0.6370 & 0.6376 & 0.6382 & 0.6382 & 0.6387 \\
\midrule
\textbf{Conformal $\gamma$} & $\gamma{=}0.6$ & $\gamma{=}1.0$ & $\gamma{=}1.2$ (Def.) & $\gamma{=}1.6$ & $\gamma{=}2.0$ \\
\midrule
Novel Coverage (5 MAE) & 89.4\% & 89.3\% & 89.2\% & 89.4\% & 89.6\% \\
Rel. Whole-Test IS $\downarrow$ & 0.974$\times$ & 0.973$\times$ & 0.974$\times$ & 0.975$\times$ & 0.975$\times$ \\
\bottomrule
\end{tabular}
\end{small}
\end{center}
\end{table}

\FloatBarrier
\section{Conceptual Positioning, Additional Analyses, and Lipophilicity Case Study}
\label{app:kappa_case}
\label{app:extra}

\begin{figure}[ht]
  \centering
  \includegraphics[width=\textwidth]{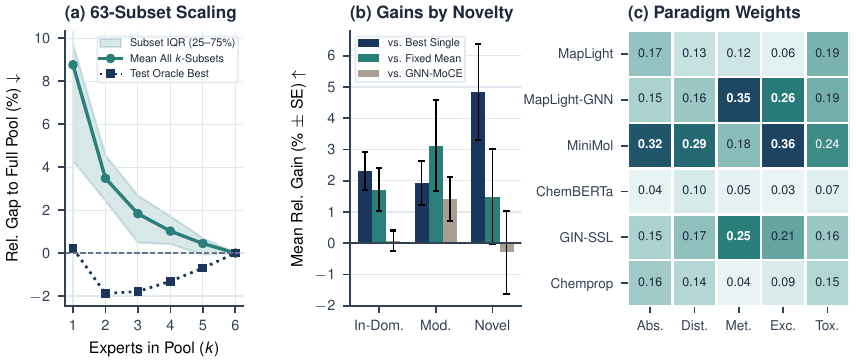}
  \caption{Additional analyses across 22 TDC-ADMET endpoints. (a) Exhaustive evaluation of all $2^6{-}1{=}63$ non-empty expert subsets showing mean gap and subset IQR (25th--75th percentiles) relative to the full 6-expert pool alongside the per-endpoint test oracle lower bound. (b) Mean relative gains ($\pm 1$ SE) of \method{} across Tanimoto novelty terciles (the novel-bin difference vs.\ GNN-MoCE is $-0.29\% \pm 1.32\%$). (c) Mean arbitration weights across the five ADMET task groups.}
  \label{fig:appendix_extra}
\end{figure}

Table~\ref{tab:positioning} positions \method{} relative to prior model-combination families.
Figure~\ref{fig:appendix_extra} summarizes exhaustive 63-subset scaling, novelty-tercile gains, and descriptive paradigm weight allocation across the five ADMET task groups.

\begin{table}[ht]
\caption{Conceptual comparison of \method{} against representative model-combination paradigms.}
\label{tab:positioning}
\vskip 0.08in
\begin{center}
\resizebox{\textwidth}{!}{\begin{tabular}{lccccc}
\toprule
\textbf{Method Family} & \textbf{Frozen Het.\ Pool} & \textbf{Instance-Wise} & \textbf{Scale Alignment} & \textbf{Local Probe / Fallback} & \textbf{ANOVA Fold-Var.\ UQ} \\
\midrule
Static Stacking / Caruana~\citep{wolpert1992stacked,caruana2004ensemble} & \checkmark & $\times$ & Partial & $\times$ & $\times$ \\
DES-KNN~\citep{cruz2018des} & \checkmark & \checkmark & $\times$ & $\times$ & $\times$ \\
SMC~\citep{chan2022smc} & \checkmark & \checkmark & $\times$ & Unsup.\ density & $\times$ \\
GNN-MoCE~\citep{yao2023gnnmoce} & $\times$ (joint GNN) & \checkmark (MLP) & $\times$ & $\times$ & $\times$ \\
Omni-Mol~\citep{wang2025omnimol} & $\times$ (shared FM) & Task-routed & $\times$ & $\times$ & $\times$ \\
\textbf{\method{} (Ours)} & \textbf{\checkmark} & \textbf{\checkmark} & \textbf{\checkmark} & \textbf{\checkmark ($d$-free, opt.)} & \textbf{\checkmark (Single-Query)} \\
\bottomrule
\end{tabular}}
\end{center}
\end{table}

\paragraph{Virtual Screening and Lipophilicity Case Study.}
On held-out Top-$10\%$ virtual screening across 22 TDC assays, \method{} achieves $2.714\times$ mean EF@10\% ($84.5\%$ precision), exceeding Caruana ($2.705\times$), GNN-MoCE adaptation ($2.679\times$), Fixed Mean ($2.652\times$), and Best Single ($2.645\times$), while trailing CatBoost (+FP, $2.768\times$) on extreme top-decile enrichment despite outperforming it on $18/22$ overall TDC metrics.
Across all 22 TDC tasks, per-paradigm own-manifold AD distance correlates positively with OOF error on $17$--$21/22$ endpoints per paradigm (per-endpoint tables are provided in the supplementary repository).
In the Lipophilicity low-disagreement blind-spot case study (Figure~\ref{fig:uncertainty}(c), unweighted disagreement cutoff $U_{\mathrm{dis}}^{\mathrm{unw}} \le 0.307$, top-$20\%$ error cutoff $0.653$), the two largest errors flagged by $U_{\mathrm{scaf}}$ strictly inside the unweighted blind spot are the dichlorophenoxy-piperidine sulfonylurea (\texttt{COc1ccccc1S(=O)(=O)NC(=O)N1CCC(N2CCC(Oc3ccc(Cl)c(Cl)c3)CC2)CC1}, true $\log D{=}0.89$, predicted $2.25$, $\text{Err}{=}1.36$, $U_{\mathrm{dis}}^{\mathrm{unw}}{=}0.220 \le 0.307$, $U_{\mathrm{scaf}}{=}0.245$ in the top $7\%$, annotated in Figure~\ref{fig:uncertainty}(c)) and the heterocyclic pyridyl-triazole derivative (\texttt{O=c1[nH]ccc2nc(-c3ccc(CN4CCC(c5n[nH]c(-c6ccccn6)n5)CC4)cc3)c(-c3ccccc3)cc12}, true $\log D{=}3.90$, predicted $2.63$, $\text{Err}{=}1.27$, $U_{\mathrm{dis}}^{\mathrm{unw}}{=}0.219 \le 0.307$, $U_{\mathrm{dis}}{=}0.162$, $U_{\mathrm{scaf}}{=}0.224$ in the top $13\%$). Both exhibit low between-paradigm spread alongside elevated leave-scaffold-out fold sensitivity.

\FloatBarrier
\section{Compute Budget, End-to-End Latency, Storage, and Reproducibility}
\label{app:compute}

Experiments ran on NVIDIA RTX 4070 Ti (12~GB) and A800 GPUs with a 16-core CPU using identical seeds and hyperparameters across all protocols (primary TDC-22 runs on the RTX 4070 Ti; nested-OOF residual fusion and external MoleculeNet experiments in Tables~\ref{tab:nested_oof_comp}--\ref{tab:molnet_uq} on the A800).
Measured single-run pipeline wall-clock times were approximately $14$ minutes for one-time multi-view feature extraction across $55{,}562$ unique SMILES ($15.1$~ms/molecule amortized across RDKit/Morgan, MiniMol, ChemBERTa, and GIN views), $95$ minutes for 5-fold Bemis--Murcko CV across all $660$ base models on TDC-22, $85$ minutes for the 22-task perturbation-isolation study, and under $30$ seconds to fit \method{} on cached predictions.
End-to-end profiling summarizes deployment cost as follows:
(i) \emph{Cached arbitration} takes $7.29$~ms median single-query latency (mean $20.23$~ms across reference sizes), $0.062$~ms/molecule batched, and $\sim 0.3$~GB peak GPU memory;
(ii) \emph{Featurization and fold-model inference} add $7.4$~ms single-query RDKit physicochemical and 2048-bit Morgan fingerprint extraction, $15.1$~ms/molecule amortized batched multi-view featurization, and $7.2$~ms single-query ($0.21$~ms/mol at batch size $64$) per 5-fold $\times$ 3-seed ResMLP ($495.9$k parameters; $28.4$~MB weight storage per neural paradigm; $32.8$~MB Lipophilicity reference cache).
All tables and figures are generated by scripts from saved experiment outputs.
All code, seeds, and reproduction scripts are available at \codeurl.

\end{document}